\documentclass[acmtog,nonacm,balance=false]{acmart}
\usepackage{booktabs}
\ifdefined\symbf
  \newcommand{\svec}[1]{\symbf{#1}}
\else
  \newcommand{\svec}[1]{\boldsymbol{#1}}
\fi
\newcommand{\bvec}[1]{\mathbf{#1}}
\newcommand{\norm}[1]{\lVert #1\rVert}
\newcommand{\ms}{\ensuremath{\mathrm{m/s}}}

\newcommand{\metrichead}[2]{\shortstack[r]{#1\\[2pt]#2\,$\downarrow$}}
\newcommand{\Geo}{\textsc{Contact Only}}
\newcommand{\K}{\textsc{Kin}}
\newcommand{\Dyn}{\textsc{Dyn}}
\newcommand{\Body}{\textsc{Body}}
\title[4D Reconstruction of Badminton Rallies]{4D Reconstruction of Badminton Rallies from Monocular Video\texorpdfstring{\\}{ }through Impact and Swing Dynamics}
\author{Kaiwen Wang}
\affiliation{\institution{Department of Electronic Engineering, Tsinghua University}\city{Beijing}\country{China}}
\author{Chenhao Liu}
\affiliation{\institution{Beijing Phybot Technology Co.}\city{Beijing}\country{China}}
\author{Wei Hu}
\affiliation{\institution{Department of Electronic Engineering, Tsinghua University}\city{Beijing}\country{China}}
\author{Kaili Zheng}
\affiliation{\institution{Department of Electronic Engineering, Tsinghua University}\city{Beijing}\country{China}}
\author{Yiming Shi}
\affiliation{\institution{Department of Electronic Engineering, Tsinghua University}\city{Beijing}\country{China}}
\author{Jinchen Fu}
\affiliation{\institution{Beijing Phybot Technology Co.}\city{Beijing}\country{China}}
\author{Xiaoyu Ren}
\affiliation{\institution{Beijing Phybot Technology Co.}\city{Beijing}\country{China}}
\author{Chenyi Guo}
\affiliation{\institution{Department of Electronic Engineering, Tsinghua University}\city{Beijing}\country{China}}
\author{Ji Wu}
\affiliation{\institution{Department of Electronic Engineering, Tsinghua University}\city{Beijing}\country{China}}
\renewcommand{\shortauthors}{Wang et al.}
\authorsaddresses{\textsuperscript{*}Corresponding authors: Chenyi Guo, \href{mailto:guochy@mail.tsinghua.edu.cn}{guochy@mail.tsinghua.edu.cn}, and Ji Wu, \href{mailto:wuji_ee@tsinghua.edu.cn}{wuji\_ee@tsinghua.edu.cn}. Ji Wu is also affiliated with the College of AI, Tsinghua University, and Beijing National Research Center for Information Science and Technology.}

\input{preprint}
\begin{document}
\hypersetup{pdftitle={4D Reconstruction of Badminton Rallies from Monocular Video through Impact and Swing Dynamics},pdfauthor={Kaiwen Wang, Chenhao Liu, Wei Hu, Kaili Zheng, Yiming Shi, Jinchen Fu, Xiaoyu Ren, Chenyi Guo, Ji Wu}}
\begin{abstract}
Reconstructing sports scenes from monocular video enables free-viewpoint replay and analysis of athletic performance. In wide shots of badminton rallies, the player's hand and racket appear small, and motion blur makes it difficult to recover racket speed and orientation at impact. We reconstruct rallies by constraining each swing with the shuttle's incoming and outgoing flights. A calibrated impact model relates the change in shuttle velocity to the orientation and motion of the racket strings. Since different swings can produce the same return, we use inverse dynamics to favor those with lower peak and sustained joint torques. On EgoHumans, we compare outgoing shuttle velocities inferred from the reconstructed swings with multiview estimates. With torque regularization, enforcing the impact constraint reduces the error from 10.37\,\ms{} to 2.95\,\ms{}. On fast forehands in held-out professional rallies, adding torque regularization to the impact-constrained fit reduces racket center displacement error by 32.3\% in a second view, indicating a more faithful reconstruction of the racket motion leading up to impact.
\end{abstract}
\begin{teaserfigure}
\centering
\includegraphics[width=\textwidth]{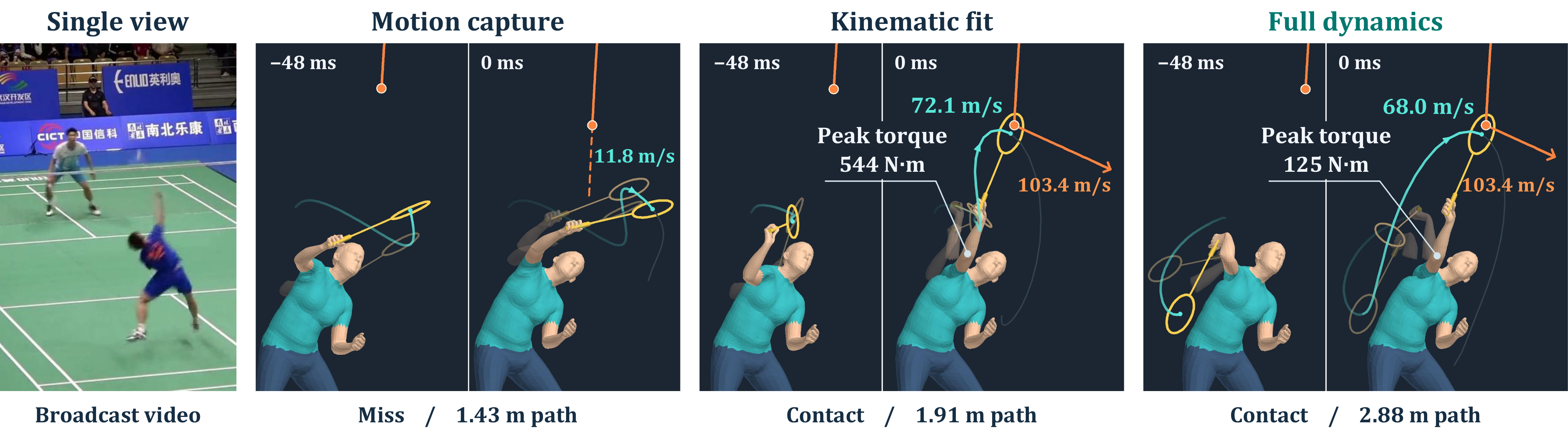}
\caption{The same overhead return reconstructed three ways. Motion capture alone misses the shuttle. Both optimized swings produce the same outgoing shuttle speed, but the torque penalty leads to a wider swing arc and lower peak elbow torque. The racket path is cyan before contact and gray afterward.}
\Description{A broadcast frame and three paired reconstructions. Both fitted swings send the shuttle out at 103.4 meters per second. The dynamics fit lengthens the three-dimensional racket path from 1.91 to 2.88 meters and reduces estimated peak elbow torque from 544 to 125 newton meters.}
\label{fig:teaser}
\end{teaserfigure}
\maketitle
\section{Introduction}
Sports broadcasts provide a rich visual record of how athletes move and interact during competition. Reconstructing these performances in 3D enables free-viewpoint replay \citep{carranza2003,rematas2018} and detailed analysis of athletic techniques. In badminton, a faithful reconstruction of a rally requires recovering both players' movements across the court, the flight of the shuttle, and the rapid swings that connect them.

Fast badminton swings pose a particular challenge for reconstruction from broadcast footage. The hand and racket appear small and often blur in motion. At 25 frames per second, the racket may be behind the player's head in one frame and past the shuttle in the next. Although monocular methods can recover player motion \citep{wham,wang2026selective} and estimate the shuttle's trajectory \citep{monotrack,pass3d}, racket speed and orientation at impact remain uncertain. Forearm rotation can turn the racket face with little effect on the projected elbow and wrist positions.

\begin{figure*}[t]
\centering
\includegraphics[width=\textwidth]{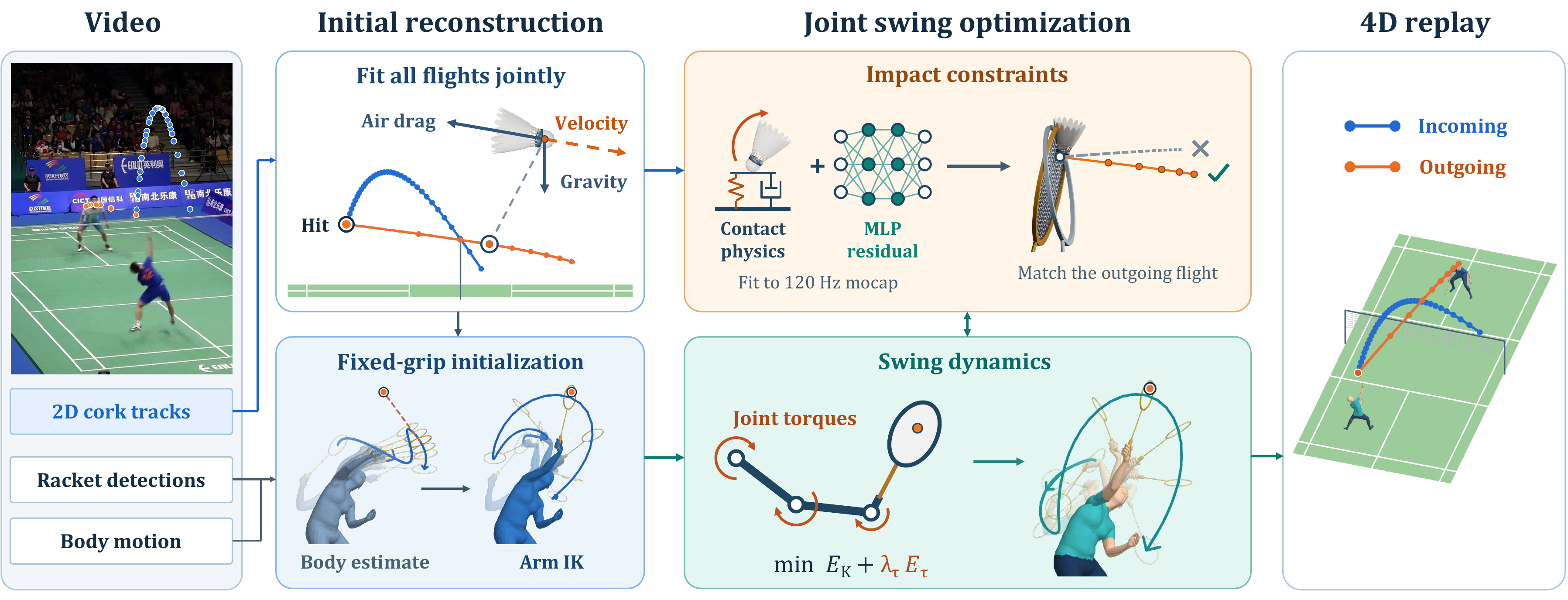}
\caption{From one court view to a two-player replay. The cork track constrains the flights on either side of a hit. Inverse kinematics brings the racket to the shuttle. The impact model then relates the motion of the strings to the outgoing flight, while joint torques guide the swing through contact. The replay connects the two players through the fitted flights.}
\Description{The top row follows the shuttle from detections to fitted flights and a predicted rebound. The lower row follows the arm from body capture to a fixed grip and a continuous swing. Both rows feed a court replay.}
\label{fig:constraint}
\end{figure*}

When we attach a racket to the reconstructed hand, the strings can miss the shuttle entirely. In one overhead stroke, the racket center lies 63\,cm from the cork at the estimated hit time (Fig.~\ref{fig:teaser}). Adjusting the arm to close this gap fixes where and when the strings meet the cork, but they can still move too slowly to produce the return. We measure the consequence on EgoHumans \citep{egohumans} by estimating the outgoing shuttle velocity in two ways. With geometric contact alone, fitting the outgoing flight directly to the images gives a mean error of 2.88\,\ms{} against a multiview reference. Applying the impact model to the same swing and incoming shuttle gives an error of 10.15\,\ms{}.

The outgoing flight provides evidence about the motion the camera missed. We fit successive flights together to estimate the change in shuttle velocity. This change constrains the velocity of the strings where they strike the cork. Through the fixed grip, it also constrains how the arm translates the wrist and rotates the hand. To model impacts beyond the speeds covered by optical capture, we combine a mechanical model of the collision with a learned correction for deviations observed during calibration.

Different preparations can still produce the same return. Both optimized swings in Fig.~\ref{fig:teaser} satisfy the impact constraint and predict an exit speed of 103.4\,\ms{}. Yet 48\,ms earlier, one racket center is 29\,cm above the shoulder and the other is 26\,cm below it. The lower racket travels farther as it accelerates toward contact. How the arm extends along that path affects the joint torques required for the same angular acceleration. Smoothing angular acceleration alone overlooks this change in leverage.

We optimize arm and racket motion continuously through contact. The fitted flights constrain what the swing must achieve, while inverse dynamics guides how the arm achieves it. With geometric contact alone, the optimizer can reduce joint torques simply by slowing the racket. Requiring the swing to produce the observed return limits this option. The optimizer can instead adjust when the arm accelerates, how far it extends and how the joints share the motion.

The outgoing velocity computed from the swing agrees more closely with multiview estimates when we enforce impact. This constraint also makes torque regularization more effective. On fast professional forehands, the reduction in racket displacement error in a second view is larger when the swing must produce the observed return than when it need only reach the shuttle. On overhead clears, the arm movements more closely resemble those of other players performing the same stroke. We connect successive swings through the fitted flights to replay the rally from new viewpoints.

\section{Related Work}
\label{sec:related}

\paragraph{Reconstruction of sports interactions.}
MonoTrack \citep{monotrack} anchors shuttle flights to player positions and fits a drag model. FreeTrack \citep{freetrack} back-projects detections onto a vertical plane through estimated hit locations. Contact geometry further constrains depth through wrist position and racket reach in badminton \citep{pass3d} or hand vertices in volleyball \citep{volley}. Concurrent work uses multiview supervision to recover players, racket heads, shuttle flights and hits in court coordinates \citep{birdseye}.

Ball motion can in turn reveal how a player struck it. In table tennis, TT3D \citep{tt3d} infers spin from ball motion, and TT4D \citep{tt4d} estimates racket orientation and velocity at impact from changes in ball velocity and spin. We propagate the impact constraint through a fixed grip to optimize the arm throughout the swing.

\paragraph{Human motion from monocular video.}
Monocular methods estimate body shape and pose in the SMPL model \citep{smpl,hmr,hmr2}. SAM 3D Body also recovers articulated hands \citep{sam3db}. Foot contact helps stabilize these estimates in world coordinates \citep{wham,wang2026selective}. Joint positions still leave axial rotation of the hitting arm ambiguous. HybrIK \citep{hybrikcv} separates this twist from the rotation that aligns a bone with its endpoints. Rapid forearm pronation contributes to racket head speed in badminton \citep{tang}, making the outgoing flight informative about arm rotation.

\paragraph{Shuttle flight and racket impact.}
The shuttle turns over after impact and decelerates rapidly under drag \citep{flip,shuttleflight}. In smashes, racket inertia affects where players strike the shuttle \citep{smash}. This location influences exit speed and direction \citep{impact}. Finite element studies examine how string tension affects contact forces \citep{fe}. For repeated inversion, we model how force on the cork translates and rotates the shuttle. As in robot table tennis \citep{conti2026}, a learned residual corrects the mechanical prediction.

\paragraph{Physics-based motion optimization.}
Video reconstruction uses ground contact \citep{contact,physcap}, inverse dynamics \citep{video2game} and interaction forces \citep{tool} to constrain motion. Tennis controllers learned from video \citep{tennis} and ball-conditioned motion priors \citep{bamp} generate responses to incoming balls. In match footage, the outgoing flight specifies which response to reproduce. Spacetime optimization provides a way to select among motions that meet this requirement \citep{space,fang}. For reaching movements, \citet{uno89} penalized changes in joint torque. We penalize peak and sustained torque magnitudes to favor swings that produce the same return with lower joint loads.

\section{Reconstructing Players and Shuttle Flights}
\label{sec:method}

The flight between two players links their swings (Fig.~\ref{fig:constraint}). We estimate both players and the shuttle in a common court frame from one calibrated view. Adjacent flights share a contact time and position. Their velocities at that event define the shot that the hitting arm must produce.

We fit the arm over a window around each return, including preparation and follow-through. The grip stays fixed as we adjust the arm and the location of contact on the strings. For playback, we blend the windows into the two player tracks and retain the fitted flight between hits. Serves lack an incoming flight and use a separate initialization.

\subsection{Player Motion and Racket Observations}
We fit a player-specific SMPL body \citep{smpl} to image and body estimates from SAM 3D Body \citep{sam3db}. We constrain translation using foot support during stance \citep{wham,wang2026selective} and a ballistic center of mass in flight. All variants start from this fit. The body provides a moving base for the hitting arm.

Motion blur can shift the apparent center of the shuttle away from the cork. We refine the leading TrackNetV3 detection \citep{tracknetv3} using three consecutive frames to locate the cork center at the end of exposure. We retain the original detections when refinement is unreliable (Appendix~\ref{app:cork}).

We use detected hoop centers and handle ends associated with the holding hand where available. We require no measured racket orientation. Derivatives and flight intervals use distinct exposures to avoid counting duplicate frames.

\subsection{Reconstructing Shuttle Flights Between Hits}
Let $\bvec b_i$ and $t_i$ denote the cork position and time of event $i$. Between events we model the shuttle as a point with quadratic drag,
\begin{equation}
 \dot{\bvec b}=\bvec v,\qquad
 \dot{\bvec v}=\bvec g-\norm{\bvec v}\bvec v/L.
 \label{eq:drag}
\end{equation}
Here $\bvec g$ is gravitational acceleration. We estimate one drag length $L$ per rally so that short, poorly observed arcs cannot trade depth against drag independently. The nominal shuttle parameters of \citet{shuttleflight} give an aerodynamic length of $4.6$\,m. We use this value as the prior mean for rallies and fix $L$ to it for isolated returns with only two partial flights. Given successive event positions and times, we shoot from $\bvec b_i$ with an initial velocity that reaches $\bvec b_{i+1}$ at $t_{i+1}$. The terminal velocity of the previous arc and the initial velocity of the next arc give $\bvec v_i^-$ and $\bvec v_i^+$.

Changes in image direction and racket reach propose candidate events. We score a sequence by how well the projected cork fits the observations, whether the players can reach the shuttle in alternation, and whether flights clear the net. Extra events incur a cost. Refinement adjusts event locations and times together with $L$. This lets a depth correction at one hit affect both adjacent arcs. We truncate flights at the net plane in cases of possible net contact. In what follows we suppress the event index.

\section{Constraining Racket Motion at Impact}
The point on the strings that meets the cork must also produce the velocity change inferred from the adjacent flights.

\subsection{Contact Geometry and Velocity Constraints}
Let $\bvec w(t)$ be the wrist center and $G(t)$ the orientation of the hand. A constant offset $\bvec o$ and rotation $M$ mount the racket to the hand. We use the same grip through preparation, contact, and recovery. To express a contact in coordinates oriented toward the outgoing side we write
\begin{equation}
 R=GM\,\mathrm{diag}(s,1,s),\qquad \bvec n=R\bvec e_3,
 \quad s\in\{-1,1\}.
\end{equation}
The sign $s$ labels the side of the strings. Relabeling the transverse axis with the normal keeps the frame right handed without moving the racket in the hand.

For a transverse and longitudinal offset $\bvec a=(x,y)$ in meters, the point on the strings and its velocity are
\begin{align}
 \bvec c(t,\bvec a)&=\bvec w+G\bvec o+R(x,\,\ell_c+y,\,0)^\top,\\
 \bvec u(t,\bvec a)&=\dot{\bvec w}+\svec\omega_G\times(\bvec c-\bvec w).
 \label{eq:velocity}
\end{align}
Here $\ell_c$ is the distance from the grip reference to the nominal string center and $\svec\omega_G$ is the world angular velocity of the hand. We optimize the offset but hold it fixed when evaluating the centered difference. This gives the velocity of the material point that strikes the cork and excludes any apparent motion from changing the contact location.

The return must satisfy two vector equations at time $t$,
\begin{align}
 \bvec c(t,\bvec a)+r\bvec n(t)&=\bvec b,\label{eq:position}\\
 F(\bvec v^-,\bvec u(t,\bvec a),R(t),\bvec a)&=\bvec v^+.\label{eq:impact}
\end{align}
The first equation aligns the cork center with the contact point displaced by $r=13$\,mm, our geometric cork radius. The second tests whether the racket can generate the outgoing velocity according to the forward impact model $F$. We require a hit inside the usable string ellipse and enforce approach and separation through $(\bvec u-\bvec v^-)\cdot\bvec n\geq 0$ and $(\bvec v^+-\bvec u)\cdot\bvec n\geq 0$, respectively.

\paragraph{Normal velocity at contact.}
Consider a known normal and frictionless contact with normal restitution $e$. The component $w=\bvec u\cdot\bvec n$ is determined by the incoming and outgoing flights,
\begin{equation}
  w=\frac{(\bvec v^++e\bvec v^-)\cdot\bvec n}{1+e}.
  \label{eq:toy}
\end{equation}
Even in this idealized case, tangential velocity is free. Nor does $w$ tell us how the wrist and hand share the motion in Eq.~\eqref{eq:velocity}. These ambiguities motivate the contact model and the motion prior, respectively.

For a calibrated model we invert the normal speed numerically. A small forward error can correspond to a large speed error if the predicted shot varies little with speed (Appendix~\ref{app:impact}).

\subsection{Racket--Shuttle Impact Model}
\label{sec:collision}
At fixed velocities and orientation, the frictionless model in Eq.~\eqref{eq:toy} ignores contact location and preserves tangential velocity. We extend it in the order tested in Table~\ref{tab:calib}. We calibrate $F$ on optical recordings and freeze it for swing optimization.

\paragraph{Off-center contact.}
Let $\bvec l=R\bvec e_2$ point along the shaft and $B=[\bvec n,\bvec l,\bvec n\times\bvec l]$ define a normal-first racket frame. Off-center strikes in our recordings rebound less strongly. A quadratic model treats opposite offsets equally and allows different length scales along and across the shaft. For $\bvec q=(y/b_l,-x/b_t)^\top$, the restitution parameter falls from its central value $e_0$,
\begin{equation}
 e_c=\mathrm{clip}(e_0-\kappa\norm{\bvec q}^2,e_{\min},e_{\max}).
\end{equation}
This reduction in $e_c$ increases damping in the normal direction, so less of the approach speed is recovered on rebound.

\paragraph{Friction and shuttle rotation.}
Friction opposes tangential slip at the cork. Since the force acts away from the shuttle's center of mass, it also turns the shuttle, changing the slip during contact. Let $\bvec v_r$ be the center-of-mass velocity relative to the strings, $\bvec r_c$ the lever from that center to the contact, and $\svec\omega$ the shuttle angular velocity. The relative cork velocity $\bvec v_c$, force per unit mass $\bvec f$ and angular momentum per unit mass $\bvec H$ satisfy
\begin{equation}
 \bvec v_c=\bvec v_r+\svec\omega\times\bvec r_c,\quad
 \dot{\bvec v}_r=\bvec f,\quad
 \dot{\bvec H}=\bvec r_c\times\bvec f.
\end{equation}
We use published shuttle dimensions \citep{kitta,nakagawa} to estimate when the skirt can touch the strings alongside the cork. Beyond this angle we smoothly shorten the effective lever to account for shared contact.

\paragraph{Force direction and energy loss.}
Changing restitution alone cannot tilt the normal force. To model deflection along the shaft, we fit a tilt toward the handle that depends on approach speed $s_n=(\bvec u-\bvec v^-)\cdot\bvec n$,
\begin{equation}
 \bvec n_c=U(\bvec n-\alpha\min(\rho,s_n/s_0)^2\,\bvec l).
\end{equation}
Here $U$ normalizes a vector. The coefficient $\alpha$ sets the tilt at $s_0$. We cap it above $\rho s_0$ to limit extrapolation. This empirical correction changes the force direction while the geometric normal in Eq.~\eqref{eq:position} stays fixed. Faster approaches compress the contact spring more deeply. We let damping grow with compression \citep{hc} so that energy loss can vary with impact speed even at the same offset. We integrate the unilateral force until separation or a time limit and return a single exit velocity $F_{\rm phys}$ to the swing solver (Appendix~\ref{app:impact}).

\paragraph{Learned residual.}
We correct the world-space prediction with a small network in racket coordinates,
\begin{equation}
 F=F_{\rm phys}+B f_\theta\left(
 \mathrm{standardize}\left[B^\top\bvec v^-,B^\top\bvec u,\bvec q\right]\right).
 \label{eq:residual}
\end{equation}
Two eight-unit tanh layers and a linear readout bound the correction for fixed weights. Beyond the recorded speed range, the physical model can still predict increasing exit speeds. A direct network with the same inputs and architecture must predict the entire velocity within its bounded output range (Section~\ref{sec:calibration}).

\section{Swing Reconstruction with Inverse Dynamics}
\label{sec:motion}
Many swings satisfy the same impact conditions. We optimize the entire swing through contact so that joint torques can guide how the arm builds up speed.

We fix the striking side using arm geometry and palm orientation (Appendix~\ref{app:fit}). Without racket detections on EgoHumans, we use the side with lower inverse kinematics cost.

Starting from inverse kinematics, we optimize the contact offset and cubic rotation splines with three coordinates each at the clavicle, shoulder and elbow and two at the wrist. We transfer axial wrist twist to the forearm while preserving hand orientation. The remaining wrist coordinates describe bending perpendicular to the forearm axis. We sample motion at 500\,Hz from 240\,ms before impact to 180\,ms after it to compute accelerations through contact. Image terms use the original exposures.

\begin{figure}[t]
\centering
\includegraphics[width=\columnwidth]{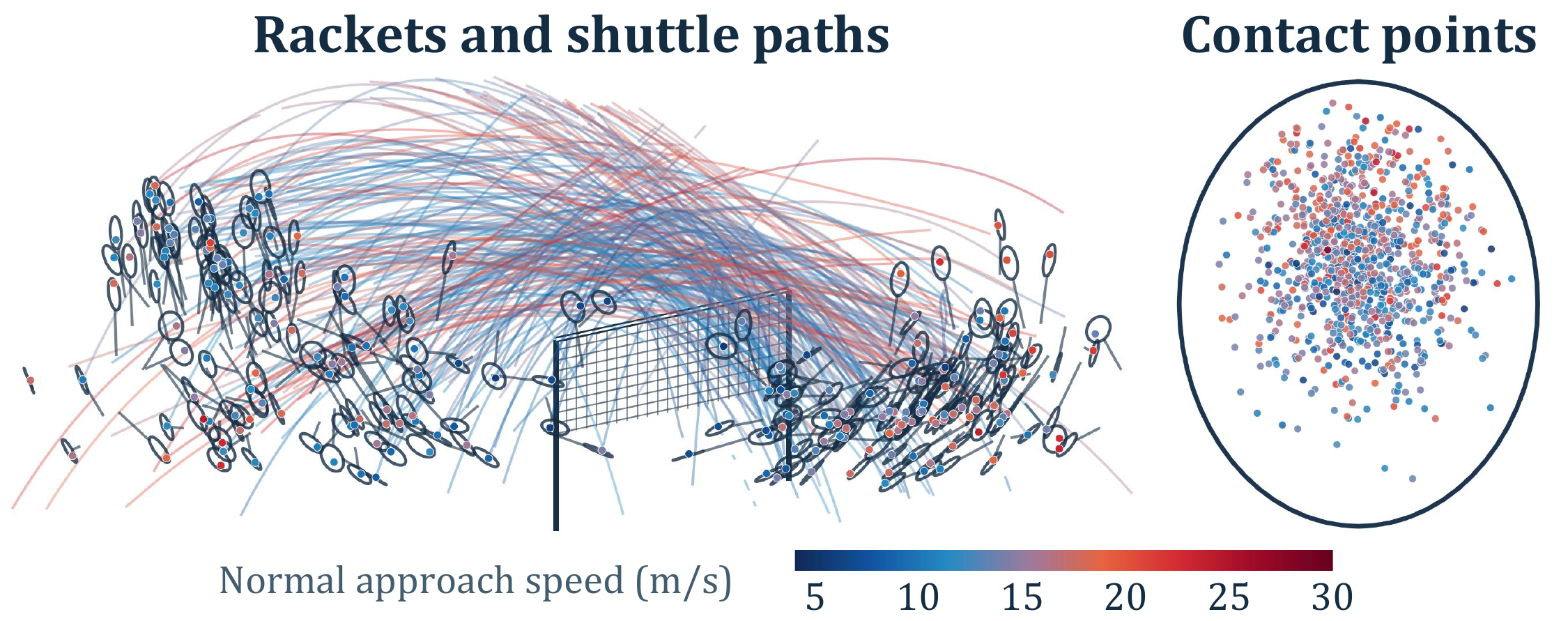}
\caption{Optical motion capture at 120\,Hz. Left, racket poses at impact and outgoing shuttle tracks for 224 strikes from one recording. The net is schematic. Right, all 1,031 estimated contact points in racket coordinates, with the tip up. Color shows the relative speed of the racket and shuttle along the string normal just before impact.}
\Description{Shuttle paths extend over a schematic net between two clusters of racket poses. Blue indicates slower approaches and red faster ones. Contact points spread across the string bed, including off-center strikes in the faster subset.}
\label{fig:capture}
\end{figure}

\subsection{Impact-Constrained Kinematic Fitting}
Both the kinematic baseline \K{} and our dynamics fit \Dyn{} enforce contact position and outgoing velocity (Eqs.~\ref{eq:position} and~\ref{eq:impact}). Let $z$ collect the spline controls, string offset and any free body and flight variables (Appendix~\ref{app:fit}). \K{} minimizes
\begin{equation}
 E_K(z)=E_{\rm obs}+E_{\rm hit}+E_{\rm joint}+E_{\rm motion}.
\end{equation}
At each supported exposure, $E_{\rm obs}$ anchors the projected elbow and wrist to the initial body projections and the racket landmarks to available image detections. It also anchors the shoulder, elbow and wrist positions and local rotations to the initial body fit. The position anchors move with any refinement of the player's translation. We allow twice as much wrist displacement along the viewing ray as across it (20 vs.\ 10\,mm), since a single image constrains depth less directly. A weaker anchor on the racket center lets the strings reach the cork.

To preserve the direction of reach while allowing forearm twist, we also penalize squared differences between observed and fitted unit bone directions for the upper arm and forearm. These directions are independent of body translation.

$E_{\rm hit}$ favors strikes near the string center, slightly toward the tip, and discourages excessive tangential slip. With preferred offset $\bvec a_0$, diagonal spatial scales $D_a$ and tangential projector $P=I-\bvec n\bvec n^\top$, we use
\begin{equation}
 E_{\rm hit}=\lambda_a\norm{D_a^{-1}(\bvec a-\bvec a_0)}^2
     +\norm{P(\bvec u-\bvec v^-)}^2/s_T^2.
\end{equation}
Both preferences are soft, so a glancing hit remains possible when needed to reproduce the outgoing flight.
$E_{\rm joint}$ penalizes implausible joint rotations, overextension, and close approaches of the racket to the body or floor.
$E_{\rm motion}$ penalizes joint angular speed and angular acceleration throughout the swing. We keep both penalties and their weights fixed when adding dynamics.

\begin{table*}[t]
\caption{Impact model evaluation. We report mean absolute errors for shuttle exit speed and inferred racket speed normal to the strings, and mean 3D distance for the shuttle path. The smash column compares predicted exit speeds with two published study means, weighted equally. Rows starting with $+$ add one term at a time, with refitting. Compression-dependent damping completes the physical model. The recording split has 1,030 usable paths.}
\label{tab:calib}
\centering
\setlength{\tabcolsep}{3pt}\begin{tabular*}{\textwidth}{@{\extracolsep{\fill}}lrrrrrrr@{}}
\toprule
&\multicolumn{3}{c}{Held-out recordings ($n=1{,}031$)}&\multicolumn{3}{c}{Faster strikes ($n=155$)} & Smashes\\
\cmidrule(lr){2-4}\cmidrule(lr){5-7}\cmidrule(l){8-8}
Contact model & \metrichead{Exit speed}{MAE (m/s)} & \metrichead{3D path}{error (cm)} & \metrichead{Normal speed}{MAE (m/s)} & \metrichead{Exit speed}{MAE (m/s)} & \metrichead{3D path}{error (cm)} & \metrichead{Normal speed}{MAE (m/s)} & \metrichead{Exit speed}{MAE (m/s)}\\
\midrule
Constant restitution & 1.346 & 101.59 & 0.882 & 2.256 & 93.78 & 1.460 & \textbf{1.239}\\
+ Off-center contact & 0.835 & 98.66 & 0.544 & 1.178 & 88.20 & 0.758 & 4.143\\
+ Friction & 0.846 & 60.84 & 0.548 & 1.174 & 61.08 & 0.756 & 3.647\\
+ Shuttle rotation & 0.626 & 25.56 & 0.445 & 1.110 & 29.24 & 0.754 & 12.367\\
+ Shorter lever at grazing incidence & 0.604 & 25.21 & 0.427 & 1.092 & 29.29 & 0.742 & 6.869\\
+ Speed-dependent normal tilt & 0.598 & 24.64 & 0.424 & 1.099 & 27.01 & 0.736 & 6.196\\
+ Compression-dependent damping & 0.557 & 24.16 & 0.405 & 0.871 & 26.03 & 0.613 & 2.676\\
\midrule
Direct network & 0.749 & 26.84 & 0.611 & 1.702 & 35.32 & 1.926 & 49.363\\
Physical model + residual & \textbf{0.515} & \textbf{20.98} & \textbf{0.375} & \textbf{0.816} & \textbf{23.69} & \textbf{0.588} & 2.104\\
\bottomrule
\end{tabular*}
\end{table*}

\subsection{Joint Torque Regularization}
In jump smashes, greater peak shoulder internal rotation moments correlate with higher racket head speeds \citep{moments}. Extending the elbow can move the racket farther from the shoulder axis, increasing the torque required for the same shoulder acceleration. A penalty on joint acceleration alone ignores this change in leverage. To capture this distinction, we represent moving segments by masses at points $\bvec p_\ell(t)$. Two equal masses on each arm segment and on the shaft with its handle preserve the mass, center of mass and inertia of a uniform rod. We distribute the remaining racket mass around the elliptical hoop so that turning the racket contributes to the arm load.
For joint $j$ at $\bvec x_j$, the moment of the inertial and gravitational forces on the distal points $\mathcal D_j$ is
\begin{equation}
 \svec\tau_j(t)=\sum_{\ell\in\mathcal D_j}
   (\bvec p_\ell-\bvec x_j)\times m_\ell(\ddot{\bvec p}_\ell-\bvec g).
 \label{eq:moment}
\end{equation}
We take second differences in world coordinates, including motion of the base. This estimate excludes the impact impulse, which enters separately in Eq.~\eqref{eq:impact}.

For each joint $j$, we divide squared torque by a joint-specific scale, $q_j=\norm{\svec\tau_j}^2/T_j^2$. This keeps the shoulder from dominating the wrist. With $\langle\cdot\rangle_t$ denoting a time average, we penalize brief peaks (first term) and sustained effort (second term),
\begin{equation}
 E_\tau=\sum_j\left[\left\langle q_j^p\right\rangle_t^{1/p}
                      +\beta\left\langle q_j\right\rangle_t\right].
 \label{eq:cost}
\end{equation}
The power $p>1$ emphasizes high loads, and $\beta$ weights the average load. The full solver \Dyn{} minimizes $E_K+\lambda_\tau E_\tau$. Setting $\lambda_\tau=0$ recovers \K{} with the same initialization and constraints. We keep a common set of weights across studies and examine the trade-off between motion and image agreement in Appendices~\ref{app:eval} and~\ref{app:tv}.
The timing of the racket drop and subsequent acceleration emerges from this optimization. We use recorded arm motions only to evaluate the resulting swings.

\paragraph{Optimization and rally assembly.}
We solve by sequential least squares programming with automatic differentiation for the motion cost and finite differences for the impact Jacobian. We recheck both contact equations at the fitted time, which can fall between playback frames. We can extend an unfinished solve or restart on the same racket side. For playback we retain the high-rate trajectory around contact and blend the rest of the swing into a 120\,Hz whole-rally track (Appendix~\ref{app:play}).

\begin{table*}[t]
\caption{EgoHumans. We report mean 3D velocity errors against multiview estimates. We compute the outgoing flight from the incoming shuttle and the fitted swing using the impact model, then fit slopes at the same exposures as the reference. Wrist velocities are in world coordinates.}
\label{tab:ego}
\centering
\setlength{\tabcolsep}{2.5pt}\begin{tabular*}{\textwidth}{@{\extracolsep{\fill}}lccrrrr@{}}
\toprule
&\multicolumn{2}{c}{Local optimization}&\multicolumn{2}{c}{Velocity errors, all 67 returns}&\multicolumn{2}{c}{Velocity errors, 16 high contacts}\\
\cmidrule(lr){2-3}\cmidrule(lr){4-5}\cmidrule(lr){6-7}
Fit & Impact & Torque & \metrichead{Wrist}{(m/s)} & \metrichead{Outgoing velocity from swing}{(m/s)} & \metrichead{Wrist}{(m/s)} & \metrichead{Outgoing velocity from swing}{(m/s)}\\
\midrule
Monocular fit (\Body) & -- & -- & 1.120 & N/A & 1.347 & N/A\\
Contact Only & Off & Off & 1.141 & 10.15 & 1.311 & 11.07\\
Contact + Torque & Off & On & 1.086 & 10.37 & 1.245 & 11.26\\
\midrule
Impact-Constrained (\K) & On & Off & 1.227 & \textbf{2.87} & 1.424 & \textbf{2.43}\\
Ours (\Dyn) & On & On & \textbf{1.076} & 2.95 & \textbf{1.195} & 2.61\\
\bottomrule
\end{tabular*}
\end{table*}

\section{Experiments}
\label{sec:eval}

We test the impact model on optical recordings, then examine whether a swing produces the observed return and agrees with a second view of the racket. We compare arm coordination with recorded clears and assess continuity across a rally.

\subsection{Flight Prediction and Racket Speed Recovery}
\label{sec:calibration}
The forward test predicts the flight from the racket. The inverse test recovers racket speed from the flight.

We fit contact models to 19 optical motion capture recordings provided by Dongyi (Fig.~\ref{fig:capture}). Of 1,054 strikes, we reserve 23 for axis calibration and score 1,031, including 1,030 with measurable flight paths. We recover the racket state from 120\,Hz rigid marker tracks and the shuttle velocities from two short flight segments (Appendix~\ref{app:impact}). Given the racket state, we measure exit speed error and mean 3D path error. We integrate Eq.~\eqref{eq:drag} with $L=4.6$\,m. We average distances from frame 15 after impact to the last visible sample within each strike, then across strikes.

We hold out one recording at a time. To test transfer to faster strikes, we also train on slower approaches in other recordings and evaluate 155 strikes from 14 recordings with normal approach speed $(\bvec u-\bvec v^-)\cdot\bvec n\geq18$\,\ms{}. Fast racket tracks often have gaps, and the highest measured approach speed is 28.6\,\ms{} (Appendix~\ref{app:impact}). Estimated approach speeds for all fast forehands in the professional tuning set (Sec.~\ref{sec:proshots}) exceed this range, with medians of 49.1\,\ms{} for \K{} and 49.2\,\ms{} for \Dyn{}.

\paragraph{Effects of contact mechanics on flight.}
Accounting for the location of a strike reduces the speed error from 1.346 to 0.835\,\ms{} on held-out recordings, yet the predicted path still misses by 98.66\,cm on average (Table~\ref{tab:calib}). Adding friction barely changes speed error but reduces path error to 60.84\,cm. Coupling the cork's slip to shuttle rotation reduces it further to 25.56\,cm. On faster strikes, compression-dependent damping reduces exit speed error from 1.099 to 0.871\,\ms{}.

\paragraph{Contribution of the learned residual.}
The direct and residual networks use the same inputs, architecture and training budget. On faster strikes, the physical model reduces path error from 35.32 to 26.03\,cm relative to the direct network. Learning a correction reduces it further to 23.69\,cm. Across ten runs, the standard deviation for the corrected model is 0.27\,cm.
The benefit depends on the type of extrapolation. When we withhold large incidence angles instead of fast approaches, the physical model alone gives more accurate paths (Appendix~\ref{app:impact}).

\paragraph{Extrapolation to smash speeds.}
Across two published mean smash speeds \citep{kingjump,smash}, the corrected model has a mean absolute error of 2.10\,\ms{}, compared with 49.36 for the direct network and 1.24 for constant restitution. These averages check the scale of extrapolation. They cannot validate individual impacts (Appendix~\ref{app:impact}).

\paragraph{Recovery of normal racket velocity.}
With measured pose, offset and tangential velocity, we estimate normal speed $w$ by minimizing squared exit velocity error. On faster strikes, accounting for contact offset reduces inverse error from 1.460 to 0.758\,\ms{}. The full physical model reaches 0.613\,\ms{}, compared with 1.926\,\ms{} for the direct network. The learned correction reduces the physical model's error by 0.025\,\ms{} (95\% interval $[-0.019,0.067]$). Changing the marker window shifts the corrected error from 0.588 to 0.722\,\ms{} (Appendix~\ref{app:impact}).

\subsection{Reproducing the Observed Shot}
\label{sec:ego}
We use EgoHumans \citep{egohumans} for development and multiview evaluation. Two fixed camera layouts yield 95 single-view windows for 67 returns, including 16 high contacts ($\geq 2$\,m). Neither layout supplies racket landmarks. We average views per return and resample recordings for paired intervals (Table~\ref{tab:ego}, Appendix~\ref{app:eval}).

The monocular fit (\Body{}) carries a fixed racket. Four local fits share the impact-informed initialization, observations, grip and racket side. Each refines body depth, contact time and position, and both flights.

\Geo{} enforces position but leaves flight independent of racket velocity. \K{} adds the velocity constraint, approach and separation inequalities, and slip cost. We add the same torque penalty to each, giving Contact + Torque and \Dyn{}, respectively.

Other cameras provide 3D joint tracks and a shuttle trajectory fitted as two line segments meeting at contact. Under drag, the slope of the outgoing segment differs from the instantaneous exit velocity. We therefore sample each reconstructed flight at the reference exposures and fit its slope using the same breakpoint and weights.

\begin{table*}[t]
\caption{Professional singles. Racket errors in a separate tracking view ($1280\times720$), averaged equally over rallies. Counts ($n$) vary by available detections. Displacement requires consecutive frames. Fast forehands are a subset of all returns.}
\label{tab:professional}
\centering
\setlength{\tabcolsep}{2pt}\begin{tabular*}{\textwidth}{@{\extracolsep{\fill}}llrrrrrrrr@{}}
\toprule
& &\multicolumn{3}{c}{All available returns} &\multicolumn{5}{c}{Fast forehands}\\
\cmidrule(lr){3-5}\cmidrule(lr){6-10}
Rallies & Error $\downarrow$ & $n$ & \K & \Dyn & $n$ & Contact Only & Contact + Torque & \K & \Dyn\\
\midrule
Held-out (31 of 42) & Center displacement (px/frame) & 156 & 48.3 & \textbf{41.6} & 27 & 74.1 & 66.7 & 67.2 & \textbf{45.5}\\
 & Center position (px) & 220 & 102.1 & \textbf{95.7} & 33 & 102.1 & 105.0 & 94.0 & \textbf{72.6}\\
 & Shaft direction ($^\circ$) & 214 & 35.9 & \textbf{33.6} & 32 & 46.8 & 48.2 & 42.3 & \textbf{25.2}\\
\midrule
Tuning (30) & Center displacement (px/frame) & 212 & 43.9 & \textbf{37.7} & 34 & 72.2 & 62.8 & 66.6 & \textbf{46.7}\\
 & Center position (px) & 324 & 85.6 & \textbf{81.7} & 47 & 108.7 & 105.0 & 102.5 & \textbf{81.5}\\
 & Shaft direction ($^\circ$) & 306 & 28.3 & \textbf{27.6} & 46 & 33.7 & 34.8 & 28.7 & \textbf{21.8}\\
\bottomrule
\end{tabular*}
\end{table*}
\begin{figure*}[!t]
\centering
\includegraphics[width=\textwidth]{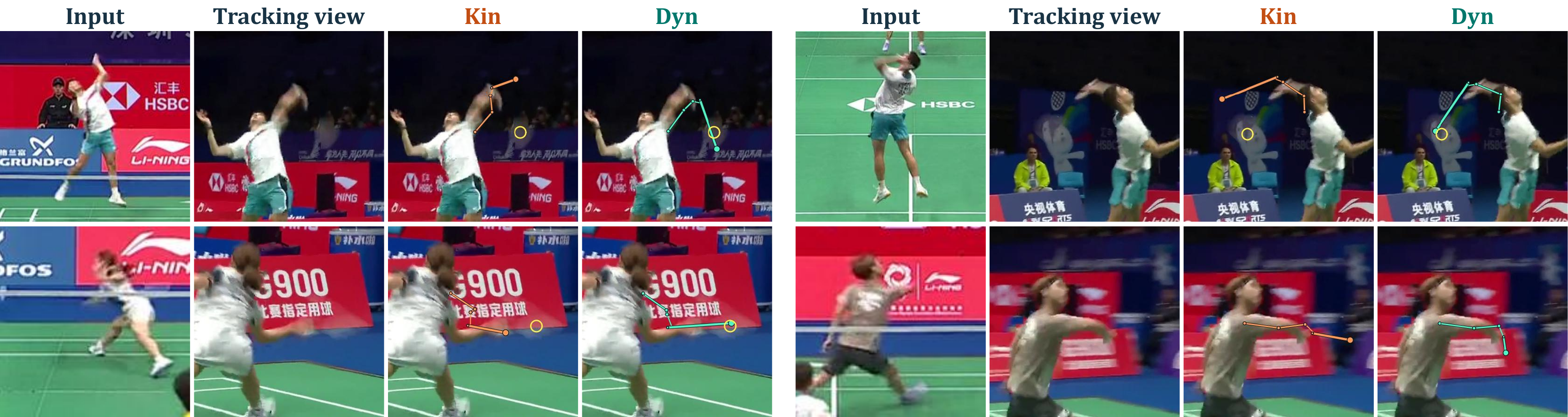}
\caption{Each group shows the broadcast input and a tracking view, first alone and then with \K{} and \Dyn{} overlaid. Dots mark projected racket centers and yellow rings mark detections.}
\Description{Two overhead forehands, a low return and a rear-court backhand. Each group shows the broadcast input, a tracking view and the two projections onto that view.}
\label{fig:camera}
\end{figure*}

\paragraph{Outgoing velocity from the swing.}
For \Geo{}, the outgoing velocity fitted to the images has a mean error of 2.88\,\ms{}. Applying the impact model to the incoming shuttle and the same swing gives 10.15\,\ms{}. Torque alone barely changes this gap. With impact enforced, both estimates coincide by construction. Their errors against multiview estimates are 2.87\,\ms{} for \K{} and 2.95\,\ms{} for \Dyn{}. Compared with Contact + Torque, \Dyn{} improves on 63 of 67 returns.

\paragraph{Wrist motion.}
We measure 3D wrist velocity errors at 20\,Hz from four exposures before impact to three after. Enforcing impact increases mean error from 1.141 to 1.227\,\ms{}. Adding torque recovers this loss on average. It reduces error by 0.151\,\ms{} with impact (58 of 67 returns improve, 95\% interval $[0.109,0.200]$) and by 0.055\,\ms{} with contact alone. Both fits finish near 1.08\,\ms{}. Table~\ref{tab:armvel} breaks down the motion relative to the elbow and shoulder.

At high contacts, wrist error falls from 1.424 to 1.195\,\ms{} (95\% interval for the reduction $[0.150,0.325]$). The improvement over \Body{} is 0.152\,\ms{} at high contacts and 0.010 at lower contacts.

\paragraph{Contact localization.}
Improved velocity estimates can coexist with substantial position errors because a constant depth offset cancels when we differentiate a trajectory. On the far half of the court, shifting contact by 1\,cm along the viewing ray changes the projected flight by a median of 0.044\,px. Across all returns, mean 3D contact error changes from 292\,mm with Contact + Torque to 296\,mm with \Dyn{}, while the input cork residual rises from 6.42 to 9.73\,px (Appendix~\ref{app:location}).

\begin{figure*}[t]
\centering
\includegraphics[width=\textwidth]{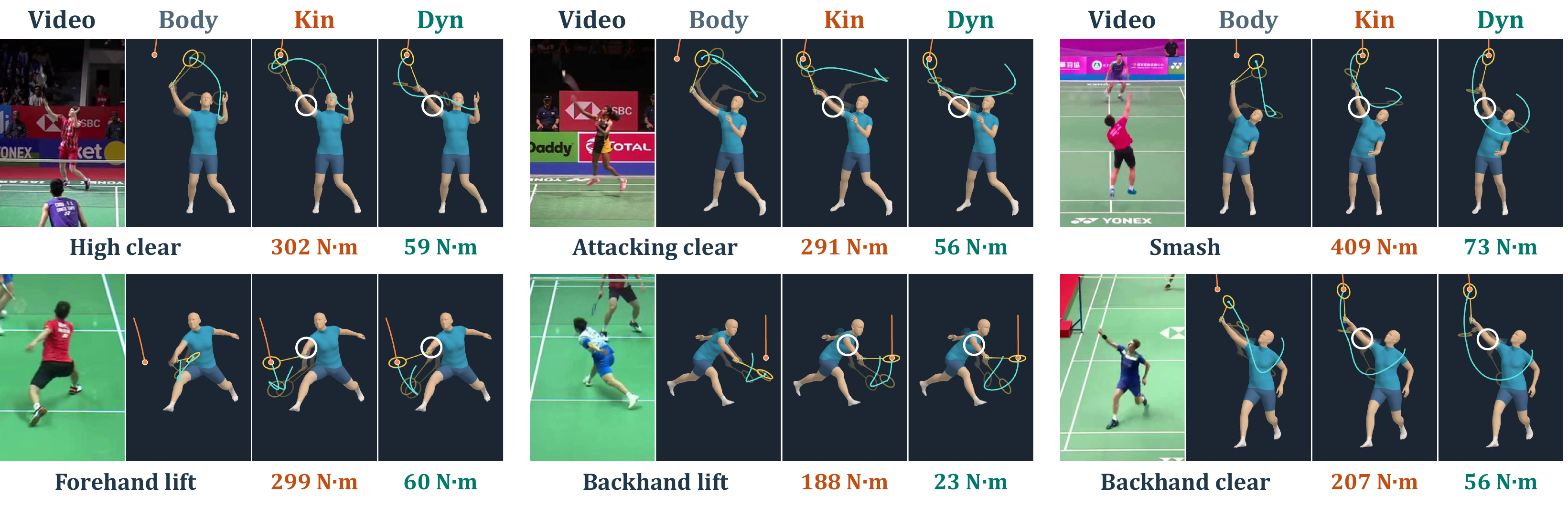}
\caption{Six returns with the same shot prescribed for \K{} and \Dyn{} in each example. The top row shows forehand overhead strokes. The bottom row shows two lifts and a backhand clear. Each group pairs the nearest video frame with three reconstructions at contact. Cyan traces the racket center over the last 150\,ms before contact. Faded arms and rackets show the swing 88 and 24\,ms before contact. Orange traces the incoming shuttle. White rings mark the elbow, with estimated peak elbow torque below.}
\Description{For each stroke, the initial racket misses the shuttle. Both optimized swings make contact. The racket traces differ in preparation, including a wider loop for the backhand lift with torque regularization.}
\label{fig:swings}
\end{figure*}

\subsection{Racket and Arm Motion in Professional Matches}
\label{sec:proshots}
We use CCTV’s multiview coverage \citep{birdseye} of seven singles matches at the 2026 China Masters. We tune on 30 rallies and hold out six others per match. We reconstruct 31 of the 42 held-out rallies (Appendix~\ref{app:new}). The broadcast supplies the input and a separate tracking camera records the racket at 25\,Hz.

In broadcasts, fast forehands are palm-side contacts at least 2\,m high with fitted exit speed $\geq50$\,\ms{}. We average errors over the last 240\,ms before impact, first by return and then by rally. We weight rallies equally and resample them for paired intervals.

\paragraph{Racket motion in the tracking view.}
On held-out rallies, adding torque regularization to \K{} reduces racket center displacement error from 48.3 to 41.6\,px/frame overall (Table~\ref{tab:professional}). On fast forehands the reduction is larger, from 67.2 to 45.5\,px/frame (32.3\%), and shaft direction error falls from $42.3^\circ$ to $25.2^\circ$.

For fast forehands, torque regularization reduces displacement error by 21.7\,px/frame when the racket must produce the observed return and by 7.4 when it need only make contact. The difference is 14.3\,px/frame (95\% interval $[7.0,21.3]$).

The corresponding reductions on the tuning rallies are 19.9 and 9.4\,px/frame (difference 10.5, $[3.6,17.9]$). Wrist alignment can conceal large differences in racket orientation. In Fig.~\ref{fig:camera} (top right), the wrists project only 4.4\,px apart, yet the steeper shaft in \Dyn{} reduces center error from 82.9 to 13.2\,px.

\paragraph{Torque and acceleration penalties.}
Joint acceleration and torque can favor different paths as the arm extends. On the tuning split, doubling the acceleration penalty in \K{} reduces displacement error from 66.6 to 65.0\,px/frame. Penalizing acceleration peaks gives 66.1. The torque penalty brings the error to 46.7 (Table~\ref{tab:smooth}). Even with constant restitution, it reduces error from 67.2 to 48.0 (Table~\ref{tab:laws}).

\paragraph{Wrist motion across views.}
On the tuning split, adding torque increases wrist error in the final 100\,ms in the input view (1.92 to 2.80\,px) but reduces it in the tracking view (53.54 to 52.26\,px). Appendix~\ref{app:tv} also reports wrist motion relative to the elbow and shoulder.

\subsection{Joint Loads and Arm Coordination}
\label{sec:transfer}
We use 110 curated rallies from TrackNetV2 \citep{tracknetv2}, FineBadminton-20K \citep{finebadminton} and RacketVision \citep{rv} for development and paired comparisons. Among 1,196 returns, we evaluate joint loads on 183 fast forehands (Sec.~\ref{sec:proshots}) and coordination on 48 forehand overhead clears. Thirty clears are also fast forehands.

\paragraph{Joint loads at fixed shot conditions.}
Both fits share the initial pose, grip, racket side, contact time and position, and shuttle velocities. We measure peak and RMS torques over the interior samples of each local swing before assembly (Eq.~\eqref{eq:moment}, Appendix~\ref{app:fixed}).

\begin{table}[t]
\caption{Estimated joint torques for 183 fast forehands. We average peak and root mean square (RMS) torque across shots. Reduction in Tables~\ref{tab:load} and~\ref{tab:transfer} is the percentage decrease from \K{} to \Dyn{}, computed from unrounded means.}
\label{tab:load}
\centering\setlength{\tabcolsep}{2pt}
\begin{tabular*}{\columnwidth}{@{\extracolsep{\fill}}lrrrrrr@{}}
\toprule
& \multicolumn{3}{c}{Peak torque (N\,m) $\downarrow$} & \multicolumn{3}{c}{RMS torque (N\,m) $\downarrow$}\\
\cmidrule(lr){2-4}\cmidrule(lr){5-7}
Joint & \K & \Dyn & Reduction & \K & \Dyn & Reduction\\
\midrule
Shoulder & 755.6 & 142.1 & 81.2\% & 210.7 & 63.2 & 70.0\%\\
Elbow & 367.1 & 75.7 & 79.4\% & 101.7 & 31.8 & 68.8\%\\
Wrist & 100.7 & 30.3 & 69.9\% & 28.0 & 11.6 & 58.6\%\\
\bottomrule
\end{tabular*}
\end{table}

The largest relative reduction in peak torque occurs at the shoulder (Table~\ref{tab:load}). Figure~\ref{fig:swings} illustrates how the changes in preparation vary by stroke. For the smash, the racket drops farther before accelerating toward the shuttle. For the backhand lift, the racket follows a wider loop below the hand. Both fits reproduce the same return in each pair. The lower row illustrates additional stroke types outside the fast forehand set.

\paragraph{Measuring arm coordination.}
Because the objective directly penalizes torque, we assess coordination against 860 recorded clears by six MultiSenseBadminton players \citep{multisense}. We identify clears by flights between opposite rear thirds of the court with an apex of at least 4\,m (Appendix~\ref{app:clear}).

\begin{table}[t]
\caption{Normalized angular velocity DTW distance for 48 clears, including 30 fast forehands. Within each fit the three segments share a path and reference strokes. Each fit selects its own matches. Improved counts clears with a lower distance under \Dyn{} than under \K{}.}
\label{tab:transfer}
\centering\setlength{\tabcolsep}{2pt}
\begin{tabular*}{\columnwidth}{@{\extracolsep{\fill}}llrrrr@{}}
\toprule
& & \multicolumn{2}{c}{DTW $\downarrow$} & &\\
\cmidrule(lr){3-4}
Clears & Segment & \K & \Dyn & Reduction & Improved\\
\midrule
All & Upper arm & 0.331 & 0.297 & 10.3\% & 46/48\\
 & Forearm & 0.441 & 0.384 & 13.0\% & 46/48\\
 & Hand & 0.490 & 0.430 & 12.1\% & 43/48\\
 & Whole arm & 0.428 & 0.376 & 12.1\% & 48/48\\
\midrule
Fast & Upper arm & 0.332 & 0.292 & 12.0\% & 30/30\\
 & Forearm & 0.441 & 0.372 & 15.7\% & 30/30\\
 & Hand & 0.489 & 0.423 & 13.5\% & 27/30\\
 & Whole arm & 0.428 & 0.368 & 14.0\% & 30/30\\
\bottomrule
\end{tabular*}
\end{table}

\begin{figure*}[t]
\centering
\includegraphics[width=\textwidth]{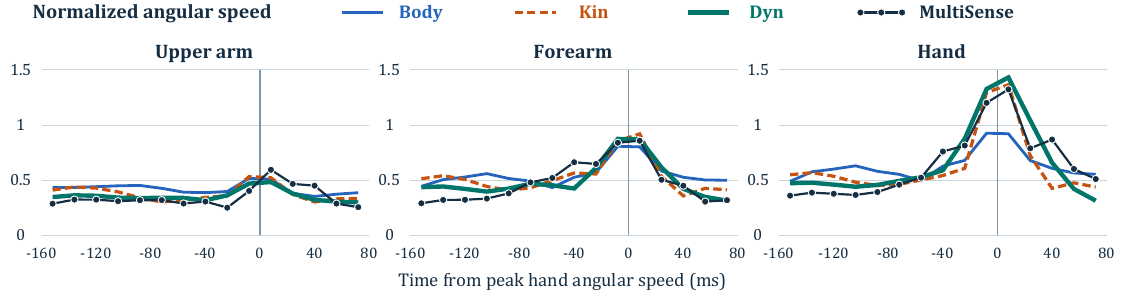}
\caption{Arm rotation in 48 overhead clears. Each curve shows mean angular speed after scaling all three segments of a stroke together. \Body{} is the initial monocular capture. The dark line connects samples from MultiSenseBadminton clears matched jointly to \K{} and \Dyn{}. We align each stroke at peak hand angular speed (0\,ms) without time warping. Five \Body{} peaks fall at the search boundary.}
\label{fig:coordination}
\Description{The initial capture has a lower hand speed peak than either optimized swing. The hand speed rises earlier with the torque penalty, closer to the recorded motion. The rise in forearm angular speed occurs later in both fits than in the recordings.}
\end{figure*}
We express world angular velocities of the upper arm, forearm and hand in torso axes, mirror left-handed strokes and align peaks in hand angular speed (Appendix~\ref{app:clear}). A shared root-mean-square scale preserves relative speeds across the arm.

Dynamic time warping \citep{dtw} aligns all three segments together within 32\,ms, so the hand cannot shift independently to compensate for late wrist action.

We average over the five closest clears per player, weighting all six players equally. Repeating the comparison without normalization also tests agreement in rotation rate.

\paragraph{Agreement with recorded strokes.}
Adding the torque penalty reduces normalized whole-arm distance on all 48 clears. The mean falls by 12.1\% overall (95\% interval 10.1--14.2\%) and 14.0\% on fast forehand clears (Table~\ref{tab:transfer}). Mean distances for \Body{}, \K{} and \Dyn{} are 0.472, 0.428 and 0.376.

Without normalization, whole-arm distance falls by 6.0\% (38 of 48 improve), mainly in the forearm and hand. Upper-arm distance falls from 12.33 to 12.13\,rad/s (20 of 48 improve).

Aligning strokes at peak hand speed reveals differences in timing (Fig.~\ref{fig:coordination}). Hand angular speed rises earlier with \Dyn{}, closer to the timing of recorded clears. The forearm accelerates later in both fits than in the recordings.

\subsection{Free-Viewpoint Rally Replay}
After reviewing events, racket sides and detections, we assemble the rally. In Fig.~\ref{fig:rallysequence}, the lunge on return five draws the opponent forward. The lift on return six gives the first player time to retreat.

\par\smallskip\noindent\begin{minipage}{\columnwidth}
\centering
\includegraphics[width=\columnwidth,trim=0bp 996bp 308bp 249bp,clip]{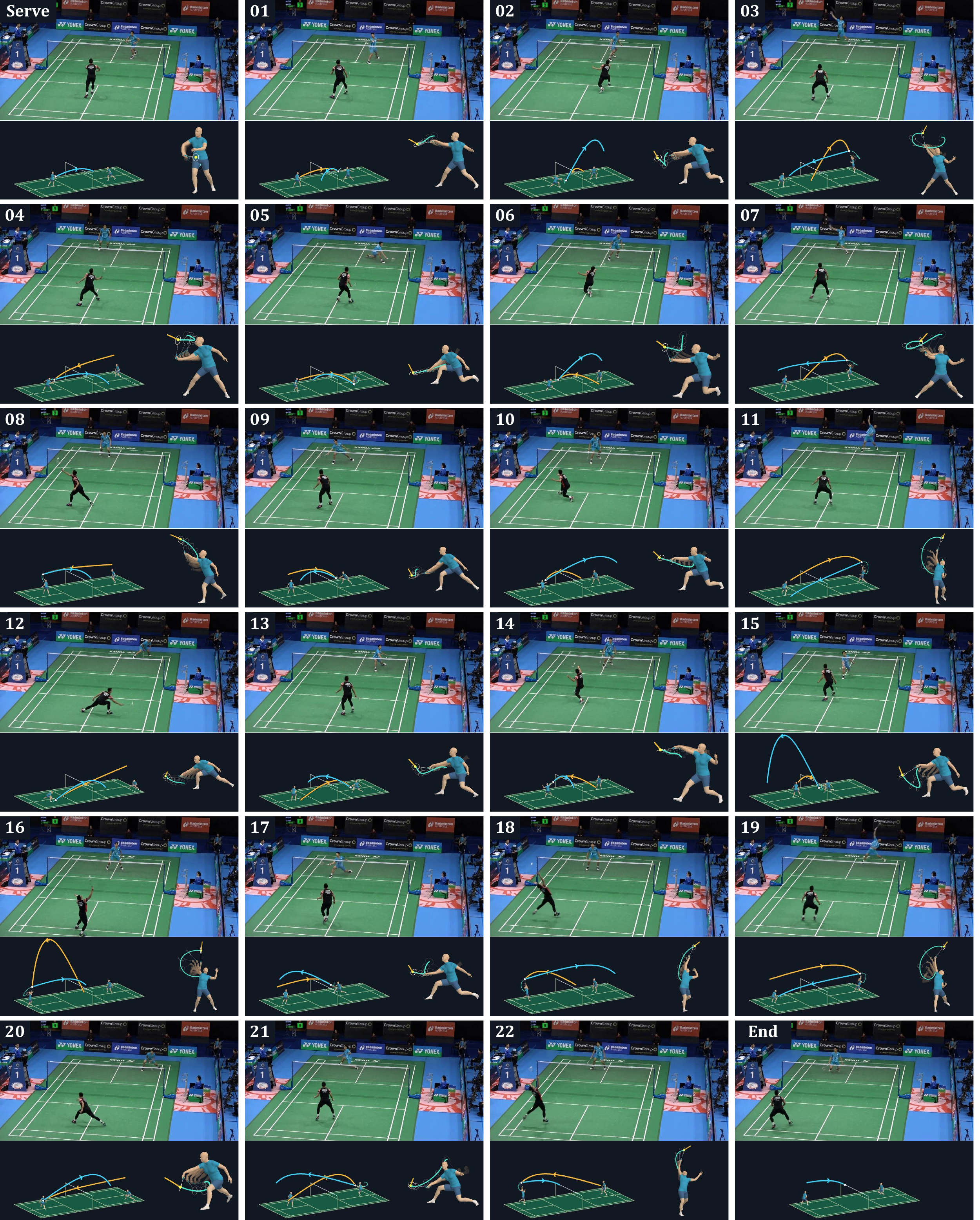}\par\nointerlineskip
\noindent\includegraphics[width=.32735\columnwidth,trim=900bp 1000bp 8bp 249bp,clip]{figures/play.pdf}\hfill%
\includegraphics[width=.66368\columnwidth,trim=0bp 750bp 608bp 499bp,clip]{figures/play.pdf}\par
\captionof{figure}{Returns 4--9 of the rally in Fig.~\ref{appfig:play}, read left to right. Each panel pairs the broadcast with an overhead view and a close-up of the hitter. The outgoing flight (blue) becomes the next incoming flight (gold). Cyan traces the racket center over the final 158\,ms before contact.}
\label{fig:rallysequence}
\Description{Six successive returns in two rows of three. The players move toward the net before a lift sends the first player back.}
\end{minipage}\par\smallskip

We blend each local swing into the full-body motion at the edges of its window. Near impact, we preserve the fitted arm motion and store the velocity of the struck point on the strings. Estimating this velocity from adjacent 500\,Hz samples changes exit velocity by 0.41\,\ms{} at the 95th percentile.

We compare local and assembled swings on the 42 of 48 clears whose shot conditions remain unchanged after assembly. Mean normalized distance to recorded strokes is 0.423 for \K{}, 0.374 for \Dyn{} and 0.373 after assembly (Appendix~\ref{app:assembled}).

\section{Discussion}
\label{sec:limits}

\paragraph{How a shot constrains the backswing.}
Requiring the swing to produce the return limits how much the racket can slow down to reduce joint loads (Table~\ref{tab:professional}).

The racket center travels farther in the final 150\,ms in Fig.~\ref{fig:teaser} but covers less distance in Fig.~\ref{appfig:motion}C. A longer path allows more room to accelerate, but extending the arm can increase inertia about the shoulder. Inverse dynamics weighs both effects throughout the swing.

\paragraph{What the video resolves.}
Three impact laws yield similar projected swings. On fast forehands in the tuning split, \Dyn{} gives mean racket displacement errors of 46.7 to 48.0\,px/frame (Table~\ref{tab:laws}). Yet the largest pairwise difference in string velocity at contact has a median of 6.05\,\ms{} (Appendix~\ref{app:tv}). Hand rotation affects string velocity through the lever arm in Eq.~\eqref{eq:velocity}. The tracking views mainly capture preparation and acceleration. Resolving orientation at impact may require faster cameras.

\paragraph{Shared flights link successive swings.}
Moving a contact along the viewing ray can change the distance the shuttle travels with little effect on its image path. For a fixed flight time, the resulting change in speed affects both the player making the shot and the opponent receiving it. A second view could help resolve this depth ambiguity.

\section{Conclusion}
A broadcast camera can miss the instant of impact and still record the resulting flight across the court. This longer observation helps constrain how the strings moved between frames. Among swings that produce the observed return, inverse dynamics favors motions that better match a second view. The replay lets viewers follow the rally or examine either player's technique in slow motion.
\clearpage

\bibliographystyle{ACM-Reference-Format}
\bibliography{refs}

@article{smpl,
  author    = {Loper, Matthew and Mahmood, Naureen and Romero, Javier and Pons-Moll, Gerard and Black, Michael J.},
  title     = {{SMPL: a skinned multi-person linear model}},
  journal   = {ACM Transactions on Graphics},
  year      = {2015},
  volume    = {34},
  number    = {6},
  doi       = {10.1145/2816795.2818013},
  articleno = {248},
  numpages  = {16}
}

@inproceedings{hmr,
  author    = {Kanazawa, Angjoo and Black, Michael J. and Jacobs, David W. and Malik, Jitendra},
  title     = {{End-to-End Recovery of Human Shape and Pose}},
  booktitle = {Proc. IEEE/CVF CVPR},
  year      = {2018},
  pages     = {7122--7131},
  publisher = {IEEE},
  doi       = {10.1109/cvpr.2018.00744}
}

@inproceedings{hmr2,
  author    = {Goel, Shubham and Pavlakos, Georgios and Rajasegaran, Jathushan and Kanazawa, Angjoo and Malik, Jitendra},
  title     = {{Humans in 4D: Reconstructing and Tracking Humans with Transformers}},
  booktitle = {Proc. IEEE/CVF ICCV},
  year      = {2023},
  pages     = {14737--14748},
  publisher = {IEEE},
  doi       = {10.1109/iccv51070.2023.01358}
}

@inproceedings{sam3db,
  author    = {Yang, Xitong and Kukreja, Devansh and Pinkus, Don and Sagar, Anushka and Fan, Taosha and Park, Jinhyung and Shin, Soyong and Cao, Jinkun and Liu, Jiawei and Ugrinovic, Nicolas and Feiszli, Matt and Malik, Jitendra and Dollar, Piotr and Kitani, Kris},
  title     = {{SAM 3D Body: Robust Full-Body Human Mesh Recovery}},
  booktitle = {Proc. IEEE/CVF CVPR},
  year      = {2026},
  pages     = {7178--7188},
  publisher = {IEEE},
  doi       = {10.1109/cvpr54509.2026.00677}
}

@inproceedings{wham,
  author    = {Shin, Soyong and Kim, Juyong and Halilaj, Eni and Black, Michael J.},
  title     = {{WHAM: Reconstructing World-Grounded Humans with Accurate 3D Motion}},
  booktitle = {Proc. IEEE/CVF CVPR},
  year      = {2024},
  pages     = {2070--2080},
  publisher = {IEEE},
  doi       = {10.1109/cvpr52733.2024.00202}
}

@inproceedings{contact,
  author    = {Rempe, Davis and Guibas, Leonidas J. and Hertzmann, Aaron and Russell, Bryan and Villegas, Ruben and Yang, Jimei},
  title     = {{Contact and Human Dynamics from Monocular Video}},
  booktitle = {Computer Vision -- ECCV 2020},
  year      = {2020},
  pages     = {71--87},
  publisher = {Springer International Publishing},
  address   = {Cham},
  doi       = {10.1007/978-3-030-58558-7_5}
}

@article{physcap,
  author    = {Shimada, Soshi and Golyanik, Vladislav and Xu, Weipeng and Theobalt, Christian},
  title     = {{PhysCap: physically plausible monocular 3D motion capture in real time}},
  journal   = {ACM Transactions on Graphics},
  year      = {2020},
  volume    = {39},
  number    = {6},
  doi       = {10.1145/3414685.3417877},
  articleno = {235},
  numpages  = {16}
}

@inproceedings{tool,
  author    = {Li, Zongmian and Sedlar, Jiri and Carpentier, Justin and Laptev, Ivan and Mansard, Nicolas and Sivic, Josef},
  title     = {{Estimating 3D Motion and Forces of Person-Object Interactions From Monocular Video}},
  booktitle = {Proc. IEEE/CVF CVPR},
  year      = {2019},
  pages     = {8632--8641},
  publisher = {IEEE},
  doi       = {10.1109/cvpr.2019.00884}
}

@inproceedings{video2game,
  author    = {Xie, Kevin and Wang, Tingwu and Iqbal, Umar and Guo, Yunrong and Fidler, Sanja and Shkurti, Florian},
  title     = {{Physics-based Human Motion Estimation and Synthesis from Videos}},
  booktitle = {Proc. IEEE/CVF ICCV},
  year      = {2021},
  pages     = {11512--11521},
  publisher = {IEEE},
  doi       = {10.1109/iccv48922.2021.01133}
}

@inproceedings{monotrack,
  author    = {Liu, Paul and Wang, Jui-Hsien},
  title     = {{MonoTrack: Shuttle trajectory reconstruction from monocular badminton video}},
  booktitle = {Proc. IEEE/CVF CVPRW},
  year      = {2022},
  pages     = {3512--3521},
  publisher = {IEEE},
  doi       = {10.1109/cvprw56347.2022.00395}
}

@inproceedings{pass3d,
  author    = {Lee, Jihoon and Park, Unsang},
  title     = {{PASS-3D: Pose-Anchored Sphere-Ray Shuttle 3D Reconstruction from Monocular Broadcast Badminton}},
  booktitle = {Proceedings of the British Machine Vision Conference 2026},
  year      = {2026},
  publisher = {British Machine Vision Association},
  doi       = {10.5244/c.40.229},
  articleno = {229},
  numpages  = {17}
}

@misc{birdseye,
  author       = {Ciro Zhang},
  title        = {{Birdseye: Full 3D Rally Reconstruction from Monocular Badminton Video}},
  year         = {2026},
  howpublished = {arXiv:2612.20641},
  doi          = {10.48550/arXiv.2612.20641}
}

@inproceedings{tt4d,
  author    = {Rahmanian, Nima and Kienzle, Daniel and Gossard, Thomas and Kalaria, Dvij and Lienhart, Rainer and Sastry, S. Shankar},
  title     = {{TT4D: A Pipeline and Dataset for Table Tennis 4D Reconstruction From Monocular Videos}},
  booktitle = {Proceedings of the 34th ACM International Conference on Multimedia},
  year      = {2026},
  pages     = {8357--8366},
  publisher = {ACM},
  address   = {New York, NY, USA},
  doi       = {10.1145/3767308.3835475}
}

@article{tennis,
  author    = {Zhang, Haotian and Yuan, Ye and Makoviychuk, Viktor and Guo, Yunrong and Fidler, Sanja and Peng, Xue Bin and Fatahalian, Kayvon},
  title     = {{Learning Physically Simulated Tennis Skills from Broadcast Videos}},
  journal   = {ACM Transactions on Graphics},
  year      = {2023},
  volume    = {42},
  number    = {4},
  doi       = {10.1145/3592408},
  articleno = {95},
  numpages  = {14}
}

@article{shuttleflight,
  author    = {Cohen, Caroline and Texier, Baptiste Darbois and Qu{\'e}r{\'e}, David and Clanet, Christophe},
  title     = {{The physics of badminton}},
  journal   = {New Journal of Physics},
  year      = {2015},
  volume    = {17},
  number    = {6},
  doi       = {10.1088/1367-2630/17/6/063001},
  articleno = {063001},
  numpages  = {17}
}

@article{kingjump,
  author = {King, Mark and Towler, Harley and Dillon, Romanda and McErlain-Naylor, Stuart},
  title = {A Correlational Analysis of Shuttlecock Speed Kinematic Determinants in the Badminton Jump Smash},
  journal = {Applied Sciences},
  year = {2020},
  volume = {10},
  number = {4},
  articleno = {1248},
  numpages = {14},
  doi = {10.3390/app10041248}
}

@article{smash,
  author    = {Towler, H. and Mitchell, S. R. and King, M. A.},
  title     = {{Effects of racket moment of inertia on racket head speed, impact location and shuttlecock speed during the badminton smash}},
  journal   = {Scientific Reports},
  year      = {2023},
  volume    = {13},
  number    = {1},
  doi       = {10.1038/s41598-023-37108-x},
  articleno = {14060},
  numpages  = {11}
}

@article{impact,
  author  = {McErlain-Naylor, Stuart A. and Towler, Harley and Afzal, Idrees A. and Felton, Paul J. and Hiley, Michael J. and King, Mark A.},
  title   = {{Effect of racket-shuttlecock impact location on shot outcome for badminton smashes by elite players}},
  journal = {Journal of Sports Sciences},
  year    = {2020},
  volume  = {38},
  number  = {21},
  pages   = {2471--2478},
  doi     = {10.1080/02640414.2020.1792132}
}

@inproceedings{egohumans,
  author    = {Khirodkar, Rawal and Bansal, Aayush and Ma, Lingni and Newcombe, Richard and Vo, Minh and Kitani, Kris},
  title     = {{EgoHumans: An Egocentric 3D Multi-Human Benchmark}},
  booktitle = {Proc. IEEE/CVF ICCV},
  year      = {2023},
  pages     = {19750--19762},
  publisher = {IEEE},
  doi       = {10.1109/iccv51070.2023.01814}
}

@article{multisense,
  author    = {Seong, Minwoo and Kim, Gwangbin and Yeo, Dohyeon and Kang, Yumin and Yang, Heesan and DelPreto, Joseph and Matusik, Wojciech and Rus, Daniela and Kim, SeungJun},
  title     = {{MultiSenseBadminton: Wearable Sensor--Based Biomechanical Dataset for Evaluation of Badminton Performance}},
  journal   = {Scientific Data},
  year      = {2024},
  volume    = {11},
  number    = {1},
  doi       = {10.1038/s41597-024-03144-z},
  articleno = {343},
  numpages  = {23}
}

@inproceedings{finebadminton,
  author    = {He, Xusheng and Liu, Wei and Ma, Shanshan and Liu, Qian and Ma, Chenghao and Wu, Jianlong},
  title     = {{FineBadminton: A Multi-Level Dataset for Fine-Grained Badminton Video Understanding}},
  booktitle = {Proceedings of the 33rd ACM International Conference on Multimedia},
  year      = {2025},
  pages     = {12776--12783},
  publisher = {ACM},
  address   = {New York, NY, USA},
  doi       = {10.1145/3746027.3758218}
}

@article{dtw,
  author  = {Sakoe, H. and Chiba, S.},
  title   = {{Dynamic programming algorithm optimization for spoken word recognition}},
  journal = {IEEE Transactions on Acoustics, Speech, and Signal Processing},
  year    = {1978},
  volume  = {26},
  number  = {1},
  pages   = {43--49},
  doi     = {10.1109/tassp.1978.1163055}
}

@inproceedings{tracknetv2,
  author    = {Sun, Nien-En and Lin, Yu-Ching and Chuang, Shao-Ping and Hsu, Tzu-Han and Yu, Dung-Ru and Chung, Ho-Yi and Ik, Tsi-Ui},
  title     = {{TrackNetV2: Efficient Shuttlecock Tracking Network}},
  booktitle = {2020 International Conference on Pervasive Artificial Intelligence (ICPAI)},
  year      = {2020},
  pages     = {86--91},
  publisher = {IEEE},
  doi       = {10.1109/icpai51961.2020.00023}
}

@inproceedings{tracknetv3,
  author    = {Chen, Yu-Jou and Wang, Yu-Shuen},
  title     = {{TrackNetV3: Enhancing ShuttleCock Tracking with Augmentations and Trajectory Rectification}},
  booktitle = {ACM Multimedia Asia 2023},
  year      = {2023},
  pages     = {1--7},
  publisher = {ACM},
  address   = {New York, NY, USA},
  doi       = {10.1145/3595916.3626370}
}

@misc{conti2026,
  title = {{Physics Models for Sim-to-Real Transfer in Professional-Level Robot Table Tennis}},
  author = {Christian Conti and Bilan Yang and Alexander Sigrist and Lorenzo Miele and Yamen Saraiji and Peter D\"urr and Naoya Takahashi},
  year = {2026},
  howpublished = {arXiv:2606.28805},
  doi = {10.48550/arXiv.2606.28805}
}

@inproceedings{space,
  author = {Witkin, Andrew and Kass, Michael},
  title = {{Spacetime constraints}},
  year = {1988},
  booktitle = {Proceedings of the 15th annual conference on Computer graphics and interactive techniques},
  publisher = {ACM},
  address = {New York, NY, USA},
  pages = {159--168},
  doi = {10.1145/54852.378507}
}

@article{fang,
  author = {Fang, Anthony C. and Pollard, Nancy S.},
  title = {{Efficient synthesis of physically valid human motion}},
  year = {2003},
  journal = {ACM Transactions on Graphics},
  volume = {22},
  number = {3},
  pages = {417--426},
  doi = {10.1145/882262.882286}
}

@article{uno89,
  author = {Uno, Y. and Kawato, M. and Suzuki, R.},
  title = {{Formation and control of optimal trajectory in human multijoint arm movement}},
  year = {1989},
  journal = {Biological Cybernetics},
  volume = {61},
  number = {2},
  pages = {89--101},
  doi = {10.1007/bf00204593}
}

@article{moments,
  author = {Ramasamy, Yuvaraj and Sundar, Viswanath and Usman, Juliana and Razman, Rizal and Towler, Harley and King, Mark A.},
  title = {{Relationships between Racket Arm Joint Moments and Racket Head Speed during the Badminton Jump Smash Performed by Elite Male Malaysian Players}},
  year = {2022},
  journal = {Applied Sciences},
  volume = {12},
  number = {2},
  pages = {880},
  doi = {10.3390/app12020880}
}

@article{tang,
  author = {Tang, Hai-peng and Abe, Kazuyoshi and Katoh, Koji},
  title = {{Three-dimensional cinematographical analysis of the badminton forehand smash: movement of the forearm and hand}},
  year = {1993},
  journal = {Japan Journal of Physical Education, Health and Sport Sciences},
  volume = {38},
  number = {4},
  pages = {291--298},
  doi = {10.5432/jjpehss.kj00003391958}
}

@article{fe,
  author = {Yin, Shih-Rong and Chang, Hung-Chih and Cheng, Kuangyou B.},
  title = {{Impact Characteristics of a Badminton Racket with Realistic Finite Element Modeling}},
  year = {2020},
  journal = {Proceedings},
  volume = {49},
  number = {1},
  pages = {106},
  doi = {10.3390/proceedings2020049106}
}

@article{flip,
  author = {Darbois Texier, Baptiste and Cohen, Caroline and Qu{\'e}r{\'e}, David and Clanet, Christophe},
  title = {{Shuttlecock dynamics}},
  year = {2012},
  journal = {Procedia Engineering},
  volume = {34},
  pages = {176--181},
  doi = {10.1016/j.proeng.2012.04.031}
}

@article{hc,
  author = {Hunt, K. H. and Crossley, F. R. E.},
  title = {{Coefficient of Restitution Interpreted as Damping in Vibroimpact}},
  year = {1975},
  journal = {Journal of Applied Mechanics},
  volume = {42},
  number = {2},
  pages = {440--445},
  doi = {10.1115/1.3423596}
}

@article{rv,
  author = {Dong, Linfeng and Yang, Yuchen and Wu, Hao and Wang, Wei and Hou, Yuenan and Zhong, Zhihang and Sun, Xiao},
  title = {{RacketVision: A Multiple Racket Sports Benchmark for Unified Ball and Racket Analysis}},
  year = {2026},
  journal = {Proceedings of the AAAI Conference on Artificial Intelligence},
  volume = {40},
  number = {5},
  pages = {3632--3640},
  doi = {10.1609/aaai.v40i5.37362}
}

@inproceedings{tt3d,
  author = {Gossard, Thomas and Ziegler, Andreas and Zell, Andreas},
  title = {{TT3D: Table Tennis 3D Reconstruction}},
  year = {2025},
  booktitle = {Proc. IEEE/CVF CVPRW},
  publisher = {IEEE},
  address = {Piscataway, NJ, USA},
  pages = {5821--5831},
  doi = {10.1109/cvprw67362.2025.00581}
}

@inproceedings{hybrikcv,
  author = {Li, Jiefeng and Xu, Chao and Chen, Zhicun and Bian, Siyuan and Yang, Lixin and Lu, Cewu},
  title = {{HybrIK: A Hybrid Analytical-Neural Inverse Kinematics Solution for 3D Human Pose and Shape Estimation}},
  year = {2021},
  booktitle = {Proc. IEEE/CVF CVPR},
  publisher = {IEEE},
  address = {Piscataway, NJ, USA},
  pages = {3382--3392},
  doi = {10.1109/cvpr46437.2021.00339}
}

@inproceedings{kitta,
  author = {Kitta, Seigo and Hasegawa, Hiroaki and Murakami, Masahide},
  title = {{Effect of Rotation about Major Axis in Flight on Shuttlecock Aerodynamics}},
  year = {2010},
  booktitle = {Proceedings of the JSME Fluids Engineering Conference},
  publisher = {Japan Society of Mechanical Engineers},
  address = {Tokyo, Japan},
  pages = {95--96},
  doi = {10.1299/jsmefed.2010.95}
}

@inproceedings{nakagawa,
  author = {Nakagawa, Kenichi and Hasegawa, Hiroaki and Kobayashi, Masaki and Murakami, Masahide},
  title = {{Effect of rotation around the major axis of a badminton shuttlecock on aerodynamic characteristics}},
  year = {2019},
  booktitle = {Proceedings of the JSME Symposium on Sports and Human Dynamics},
  publisher = {Japan Society of Mechanical Engineers},
  address = {Tokyo, Japan},
  pages = {C-28},
  doi = {10.1299/jsmeshd.2019.c-28}
}

@misc{bamp,
  author = {Kaiyan Zhang and Yumin Guo and Jinrui Han and Kai Han},
  title = {{Learning What Rewards Cannot Teach: A Ball-Conditioned Motion Prior for Humanoid Racket Sports}},
  year = {2026},
  howpublished = {arXiv:2612.08939},
  doi = {10.48550/arXiv.2612.08939}
}

@misc{volley,
  author = {No{\^a}m Boussouf and Adrien Maglo and Mohamed Chaouch and Hideo Saito},
  title = {{Volley3D: Unified 3D Full-Sequence Reconstruction from Monocular Broadcasts}},
  year = {2026},
  howpublished = {arXiv:2610.38358},
  doi = {10.48550/arXiv.2610.38358}
}

@article{wang2026selective,
  author = {Kaiwen Wang and Kaili Zheng and Wei Hu and Yiming Shi and Chenyi Guo and Ji Wu},
  title = {Selective Transfer of Motion Priors for Monocular and Multi-View Human Motion Capture},
  journal = {arXiv preprint arXiv:2612.41765},
  year = {2026},
  doi = {10.48550/arXiv.2612.41765}
}

@article{freetrack,
  author = {Kun Yu and Changlong Jiang and Haohong Kuang and Hang Xu and Jinghong Zheng and Tian Xia and Jun Zhang and Yang Xiao},
  title = {Robust {3D} shuttlecock trajectory reconstruction via environmental geometric invariants from monocular video},
  journal = {Machine Vision and Applications},
  year = {2026},
  volume = {37},
  number = {6},
  articleno = {167},
  doi = {10.1007/s00138-026-01929-3}
}

@article{carranza2003,
  author = {Joel Carranza and Christian Theobalt and Marcus A. Magnor and Hans-Peter Seidel},
  title = {Free-viewpoint video of human actors},
  journal = {ACM Transactions on Graphics},
  year = {2003},
  volume = {22},
  number = {3},
  pages = {569--577},
  doi = {10.1145/882262.882309}
}

@inproceedings{rematas2018,
  author = {Konstantinos Rematas and Ira Kemelmacher-Shlizerman and Brian Curless and Steve Seitz},
  title = {Soccer on Your Tabletop},
  booktitle = {Proc. IEEE/CVF CVPR},
  year = {2018},
  pages = {4738--4747},
  doi = {10.1109/CVPR.2018.00498}
}
\clearpage
\appendix
\raggedbottom

\section{Shuttle Localization}
\label{app:cork}

We estimate the cork position at the end of exposure. At high speeds the center of the motion streak can trail this position by several pixels.

\subsection{Cork Localization from Video}
We initialize a shared image encoder from a single-frame localization model. Each training example consists of three $64\times64$ RGB crops centered on detections in the current and two preceding frames. The network uses relative displacements and validity flags to weight the features from the two earlier crops. A heatmap localizes the projected center of the rounded cork tip. We also train the network to reject crops that miss the shuttle. We perturb crop position, scale and brightness and randomly drop or mismatch earlier detections.

For temporal training we mix broadcast footage from TrackNetV2 and RacketVision with first-person clips and shuttle images from the ETH collection. Targets include visually estimated and automatically generated labels. For EgoHumans we use the model after 900 updates with a fixed heatmap width. For broadcast footage we start from the same single-frame model and train for 2,700 updates with a larger pool of broadcast examples. We scale the target heatmap width with the estimated cork size.

The broadcast training pool includes candidate crops from the source videos of 60 of the 110 replay rallies. We separately check arm coordination on the 14 clears from the remaining videos (Sec.~\ref{app:effect}).

\paragraph{Candidate selection.}
In broadcast footage we fall back to the original detection if the local estimate is unreliable. In EgoHumans, simultaneous games can put several shuttles in view. We keep up to four peaks of the TrackNetV3 heatmap along with the refined position of the strongest peak. During flight initialization we select the candidate closest to the projected trajectory among those with scores above 0.1. Frames without an eligible candidate contribute no image residual. We fix these associations for joint fitting.

\subsection{Effect on Swing Reconstruction}
\label{app:effect}
We compare TrackNetV3 with and without cork refinement, keeping body estimates, camera calibration and evaluation clocks fixed.

\paragraph{Coverage and accuracy.}
With fixed proposals and camera layouts, 83 of 159 EgoHumans windows pass the flight checks (Appendix~\ref{app:eval}) using TrackNetV3 alone and 95 with refinement. On the 81 windows passing both, refinement lowers the outgoing velocity error of \Dyn{} from 3.34 to 3.01\,\ms{}.

\newpage
\noindent\begin{minipage}{\columnwidth}
\captionof{table}{Swing reconstruction with and without cork refinement. The first pair adds impact to Contact + Torque. The other pairs add torque to impact-constrained kinematics (\K{}). \Dyn{} includes both terms. Lower is better.}
\label{tab:cork}
\centering\small
\begin{tabular*}{\linewidth}{@{\extracolsep{\fill}}lrr@{}}
\toprule
Swing fit & TrackNetV3 & + refinement\\
\midrule
\multicolumn{3}{@{}l}{\emph{EgoHumans: outgoing velocity from swing (\ms{})}}\\
Contact + Torque & 10.42 & 10.37\\
\Dyn{} & 3.33 & 2.95\\
\midrule
\multicolumn{3}{@{}l}{\emph{Fast forehands: racket center displacement error (px/frame)}}\\
\K{} & 68.98 & 67.20\\
\Dyn{} & 48.55 & 45.49\\
\midrule
\multicolumn{3}{@{}l}{\emph{Overhead clears: normalized whole-arm DTW}}\\
\K{} & 0.430 & 0.428\\
\Dyn{} & 0.378 & 0.376\\
\bottomrule
\end{tabular*}
\end{minipage}\par

\paragraph{Impact under different detections.}
Table~\ref{tab:cork} holds the stroke samples fixed. On the 95 windows selected with refinement (67 returns), enforcing impact lowers the outgoing velocity error under both input conditions. Our standard evaluation also uses the local model in the reference views. We therefore repeat the evaluation using only the strongest unrefined peak in each reference view. With refinement removed from both the input and reference, enforcing impact reduces outgoing velocity error from 10.37 to 3.08\,\ms{}.

\paragraph{Swing motion.}
We repeat stroke detection and flight reconstruction on the 42 held-out professional rallies. Each version produces swings in 31 rallies. On the same 27 fast forehands, torque regularization reduces the racket center displacement error in the tracking view by 29.6\% with TrackNetV3 alone and 32.3\% with refinement.

Both versions recover all 48 overhead clears in the 37 rallies used for comparison with MultiSenseBadminton. Torque regularization reduces normalized whole-arm distance by 12.2\% with TrackNetV3 alone and 12.1\% with refinement. For the 14 clears from videos outside the broadcast training pool, the distance with refined detections falls from 0.402 to 0.366.

\clearpage
\section{Impact Calibration and Inversion}
\label{app:impact}
\paragraph{Measurements.}
Of 1,054 optical strikes, we reserve 23 for axis calibration. One remaining strike lacks a scorable path. The median distance from the estimated contact point to the racket center is 45\,mm and the 90th percentile is 85\,mm. The last visible sample can precede landing. The optical data are separate from the MultiSenseBadminton reference library. We fit a rigid racket to three successive marker samples at 120\,Hz and fit shuttle flights to frames $[-13,-2]$ and $[3,14]$ relative to the event anchor. Contact occurs when the incoming cork center reaches 13\,mm from the moving string plane. The window ends one frame before the event anchor or, for 315 scored strikes with evidence that the anchor still precedes contact, at the anchor itself. The estimate supplies both the normal speed for scoring and the tangential input.

\paragraph{Coverage at high speed.}
For tracking coverage alone, we examine 29 recordings without requiring a shuttle detection. The impact evaluation uses 19 recordings with paired racket and shuttle tracks. For each frame $i$ with four consecutive valid racket positions ending at $i$, we estimated rigid-body origin speed as $60\|\bvec p_i-\bvec p_{i-2}\|$ in m/s. We count a gap if any of the next six positions is missing (Table~\ref{tab:gaps}).
\par\smallskip\noindent\begin{minipage}{\columnwidth}
\captionof{table}{Gaps in optical racket tracks. Each window covers the six frames after the speed estimate.}
\label{tab:gaps}
\centering
\begin{tabular}{@{}lrr@{}}
\toprule
Origin speed (m/s) & Windows with gaps & Fraction\\
\midrule
$[4,8)$ & 514 / 116,202 & 0.44\%\\
$[8,12)$ & 936 / 20,940 & 4.47\%\\
$[12,16)$ & 786 / 4,135 & 19.01\%\\
$[16,30)$ & 277 / 444 & 62.39\%\\
\bottomrule
\end{tabular}
\end{minipage}\par\smallskip
Of 27 recordings covering both 4--8 and 12--30\,\ms{}, 25 had more frequent gaps in the faster band. Windows overlap and include motion away from contact. Origin speed differs from the relative normal speed at the strings. These counts describe tracking availability, not the fraction of missed impacts.

For the 155 faster strikes retained for calibration tests, all 12 outgoing samples per strike could be associated with a shuttle point. In 128 strikes the association spanned multiple marker IDs. Selection requires usable tracks on both sides of impact, so these data cannot establish the shuttle dropout rate.

\paragraph{Notation.} For the numerical model in SI units, write $\tilde n=n_c$ and $s_c=(u-v^-)\cdot\tilde n$. The damping parameter depends on the contact offset through $e_c$.

\paragraph{Geometry.}
The nominal drag length $2m/(\rho_{\rm air}C_D A)$ is 4.58\,m for $m=5$\,g, $\rho_{\rm air}=1.2$\,kg/m$^3$, $C_D=0.65$ and $A=28$\,cm$^2$. We fit $L$ in $[3.35,6.05]$\,m. For string offsets in mm we enforce
\[
 (x/94)^2+(y/119)^2\leq0.99^2,
\]
leaving a one percent margin inside the usable ellipse. We differentiate the same string point at offsets of $\pm0.1$\,ms.

The offset scales $b_l,b_t$ describe how the rebound varies across the strings. They are independent of the ellipse used to restrict the contact location.

\subsection{Numerical Integration during Contact}
Over the contact substeps we hold the string point velocity $u$ fixed.
Initialize relative velocity $v_r=v^--u$, shuttle axis $b=U(v^-)$, specific angular momentum $H=0$ and compression $\delta=0$. Here $U$ returns a unit vector.
Let $\theta$ be the angle between $-v^-$ and $n$. We use the skirt and cork geometry to determine the incidence angle $\theta_0$ at which the skirt can first reach the strings. For angles in degrees, the effective lever decreases smoothly toward grazing contact,
\begin{align}
 z&=\mathrm{clip}((\theta-\theta_0)/(90-\theta_0),0,1),\\
 d&=1-\big[z^2(3-2z)\big]^{\gamma}.
\end{align}
Let $I_\perp$ and $I_\parallel$ be the transverse and axial moments of inertia per unit mass. The inverse inertia maps $H$ to angular velocity. The lever combines axial and surface offsets of lengths $l_b$ and $l_N$,
\begin{align}
 \omega&=I_\perp^{-1} H+(I_\parallel^{-1}-I_\perp^{-1})b(b^\top H),\\
 r&=d(l_b b-l_N N).
\end{align}
Here $N=\tilde n$ except when $b\cdot\tilde n>0$ and $d>0$, when we normalize the component of $\tilde n$ perpendicular to $b$. The relative contact velocity is $v_c=v_r+\omega\times r$. Set $\dot\delta=-v_c\cdot\tilde n$ and $v_t=v_c+\dot\delta\tilde n$.
With $[x]_+=\max(0,x)$, natural frequency $\omega_0$ and compression scale $\delta_*$, the force per unit mass is
\begin{align}
 a_n&=\left[\omega_0^2[\delta]_+
       +2\zeta\omega_0\left(\tfrac{[\delta]_+}{\delta_*}\right)^\eta
          \dot\delta\right]_+,\\
 f&=a_n\left(\tilde n-
             \frac{\mu v_t}{\max(\norm{v_t},\epsilon s_c)}\right).
\end{align}
The exponent $\eta$ controls the increase in damping with compression. The slip scale $\epsilon s_c$ smooths the transition to sliding friction with coefficient $\mu$.
At zero tangential speed the friction contribution is zero. We determine $\zeta$ by bisection of $2\zeta A(\zeta)=-\log e_c$, using $A(\zeta)=\arccos(\zeta)/\sqrt{1-\zeta^2}$ below one, its limiting value one at unity, and $\mathrm{arcosh}(\zeta)/\sqrt{\zeta^2-1}$ above one.
We integrate $\dot v_r=f$, $\dot H=r\times f$, $\dot b=\omega\times b$ and $\dot\delta$ with an explicit midpoint step of $1/128$\,ms. We normalize $b$ after each step. We always take the first step. We stop at the start of any later step with nonpositive unclamped normal force, or after 6\,ms. With $s_c\leq0$ and nonzero slip, the initial compression stays nonpositive, the physical impulse vanishes and the step returns the incoming velocity. The learned correction still applies in numerical replay. The approach constraint uses the geometric normal. The output $v_r+u$ is the center-of-mass velocity in world coordinates. We use this translational velocity as the initial slope of the cork trajectory and neglect the separate motion of the cork during turnover. We integrate the impulse over finite time but join the flights at a single time and position. 

\paragraph{Physical terms in Table~\ref{tab:calib}.}
The constant model sets $\kappa$, friction, lever and tilt to zero and uses linear damping. We successively fit $\kappa$, enable friction, introduce the lever with $d=1$, taper it by incidence, and fit the normal tilt. The final physical row replaces the constant damping multiplier 1 with $([\delta]_+/\delta_*)^{\eta}$. At each step we refit the active parameters by bounded least squares with a smooth $L_1$ loss on the three components of outgoing velocity error in the training recordings.

\subsection{Residual Calibration}
For swing fitting we use a single residual network trained on the calibration pool. The calibration recordings, fitted coefficients and trained weights are not distributed. Both networks use two eight-unit tanh layers, a linear output and 200 AdamW steps.

We express both velocities in the contact frame. We standardize the two velocity vectors and the scaled contact offsets using training-set statistics. We fit the physical parameters and train the network within each fold. We use full training batches, learning rate 0.009, weight decay 0.02 and a smooth absolute loss on velocity components with squared parameter penalty 0.001. The residual network also penalizes the squared correction with weight 0.025. Table~\ref{tab:calib} reports mean scores from ten individual network fits per architecture. The inverse comparison averages per-strike errors across seeds before resampling recordings 10,000 times. The residual is rotated back to world coordinates before addition.

\subsection{Inverse Estimates and Transfer Tests}
For a general contact model, fix the pose, offset, incoming flight and tangential velocity $\bvec u_T$. Write $h(w)=F(\bvec v^-,\bvec u_T+w\bvec n,R,\bvec a)$. At an interior trial speed, let $J=dh/dw\ne0$ and $\svec\epsilon=\bvec v^+-h(w)$. A local least-squares update is
\begin{equation}
 \Delta w \simeq \frac{J^\top \svec\epsilon}{J^\top J}.
 \label{eq:inv}
\end{equation}
Only the component of the prediction error along $J$ changes this estimate to first order. Thus a model that predicts flight accurately need not give a correspondingly accurate estimate of racket speed. The full solver allows contact geometry and tangential motion to vary together.

We fix the geometric normal $n$ and recompute the effective force direction $n_c(w)$ for each trial $u=u_T+wn$. We minimize squared exit velocity error over $w\in[v^-\cdot n,v^+\cdot n]$. We search 129 uniform samples, keep the endpoints and refine the best neighborhood with 20 golden-section steps.

\paragraph{Smash speeds.}
We assume perpendicular incoming and normal directions and central strikes at normal racket speeds of 56.3 and 52.0\,m/s for \citet{kingjump} and \citet{smash}, respectively, with zero tangential velocity. For each study we average predictions over nine incident flights before computing absolute error against the published mean. Both networks use the full capture pool. The studies informed model design but their speeds did not enter the loss.

\paragraph{Transfer to unfamiliar angles.}
We withheld approaches at incidence angles of at least $45^\circ$ and excluded their recording groups from training. On 264 valid paths from 265 test strikes, mean error rose from 29.47\,cm for the physical model to 33.72\,cm after adding the mean correction from three networks. The 155 faster test strikes have normal approach speeds of 18.01 to 28.60\,m/s (median 19.38). Each of the 14 folds excludes one test recording and uses 675 to 857 training strikes below threshold under all three velocity estimates used in screening.

\subsection{Forward and Inverse Comparisons}
For fixed geometry and tangential velocity, Eq.~\ref{eq:inv} gives the first-order bound $|\Delta w|\lesssim \|\Delta v\|/\|J\|$ for a perturbation $\Delta v$ of the target velocity. Table~\ref{tab:markers} compares two marker windows for estimating racket speed.
\begin{table}[h]
\caption{Normal racket speed error in m/s on the faster capture split. Both marker windows end at the same exposure.}
\label{tab:markers}
\centering
\begin{tabular*}{\columnwidth}{@{\extracolsep{\fill}}lrr@{}}
\toprule
Model & \metrichead{3 samples}{MAE (m/s)} & \metrichead{4 samples}{MAE (m/s)}\\
\midrule
Constant restitution & 1.460 & 1.618\\
Direct network & 1.926 & 1.889\\
Physical model & 0.613 & 0.795\\
Physical model + residual & \textbf{0.588} & \textbf{0.722}\\
\bottomrule
\end{tabular*}
\end{table}

Across all 19 folds the inverse error changes from 0.405 to 0.375\,m/s with the correction. At incidence below $45^\circ$ the means are 0.332 and 0.333\,m/s (766 strikes). At larger angles they are 0.616 and 0.498\,m/s (265 strikes). These folds allow other recordings at similar angles during training. On the faster split the change between measurement windows exceeds the difference between the two physics variants. We interpret that difference with the paired interval in Sec.~\ref{sec:calibration}.

\section{Swing Optimization Details}
\label{app:fit}
We divide the three position equality residuals by 0.05\,m and the three velocity equality residuals by 10\,m/s for conditioning. These are scaling constants, not allowed contact errors. The image model uses the hoop center 503\,mm along the shaft and a handle endpoint at $-37$\,mm, measured from the grip reference. The nominal contact origin is at 505\,mm. The former point represents the visual detector target and the latter defines the origin for the string offsets.

\paragraph{Fixed transform.}
For SMPL wrist rotation $G$ in the right arm convention we use the following wrist-local mount, before orienting the face. Columns give the transverse, shaft and normal axes. We round here to five decimals.
\[
 o=(-0.08918,-0.03461,0.01324)^\top\,\mathrm{m},
\]
\[M=\begin{pmatrix}
 .83081&-.52473&.18549\\
 .25822&.06818&-.96368\\
 .49303&.84853&.19214
\end{pmatrix}.
\]
For the mirrored mount use $Jo$ and $JMJ$ with $J=\mathrm{diag}(-1,1,1)$. This keeps the basis right handed.

\paragraph{Racket face selection in broadcast video.}
Both sides of the racket satisfy the contact checks on 1,193 of 1,196 broadcast returns. Writing $\bvec S$ for shoulder and $\bvec E$ for elbow, we compute
\begin{equation}
 d=-[U(\bvec E-\bvec S)\times U(\bvec b-\bvec w)]
             \cdot U(\bvec v^+-\bvec v^-).
\end{equation}
When both sides are feasible, we use the sign of $d$ with a correction from the observed palm orientation. The correction matters most when the change in shuttle velocity lies nearly in the plane of the arm and racket. Its weight decreases with missing hand observations. We retain a sole feasible side.
In canonical handedness we select the sign of $2d+(k/3)h$, where $h$ is half the difference in median palm agreement between the candidate grips and body estimates. Among the nearest three exposures, $k$ have valid observations.

\subsection{Segment Geometry}
We assign 1.8, 1.1, 0.4 and 0.04\,kg to the upper arm, forearm, hand and shaft with handle, respectively. The two masses per segment lie at fractions $1/2\pm1/(2\sqrt{3})$ along its length. The arm segments run from shoulder to elbow, elbow to wrist, and wrist to the hand endpoint. The shaft and handle run from $-37$ to 375\,mm along the racket axis. For grip reference $h$ and racket axes $[a,l,n]$, the hoop samples lie at
\begin{equation}
 h+0.503l+0.101\cos(\phi)a+0.128\sin(\phi)l,
 \quad \phi=2\pi k/16
\end{equation}
for $k=0,\ldots,15$. Each hoop mass is $0.045/16$\,kg.
The torque about the shoulder includes all points. The elbow excludes upper-arm points, and the wrist excludes upper-arm and forearm points. Since the arm masses lie on segment axes, resistance to axial rotation comes in part from distal masses away from those axes. This approximation can underestimate the cost of rapid axial motion.

\subsection{Trajectory Parameterization and Regularization}
We optimize from 240\,ms before to 180\,ms after impact. Let $A$ be the initial forearm orientation, $W$ the wrist rotation relative to the forearm and $u$ the resting forearm axis. The shortest rotation $S$ from $u$ to $Wu$ leaves a residual twist $T=S^\top W$ about $u$. Replacing $(A,W)$ with $(AT,T^\top W)$ preserves the hand orientation $AW$.
We use 20 controls per joint and two string offsets. Write $r=|t/0.02-j|$ for time in seconds relative to impact and $j=-11,\ldots,8$. Each cubic basis function is $(4-6r^2+3r^3)/6$ below one and $[2-r]_+^3/6$ otherwise. There are no additional endpoint controls. We start with zero increments. The weighted sums of three-vectors left-multiply the initial world rotations of clavicle, upper arm and forearm through the exponential map. The two wrist increments add to the local swing vector in the plane normal to the forearm.

For the fixed-shot comparison we start from the selected inverse kinematics trajectory and its string offset. At each iteration we apply these rotations, sum the rotated bone vectors to recover the wrist, evaluate the fixed grip and differentiate the same string point on either side of contact. We pass the scaled position and velocity residuals as equalities to SLSQP. We bound each rotation increment coefficient by 1.5 radians in magnitude and each string increment by eight offset scales. We use tolerance $10^{-6}$ and up to 1,000 iterations. If the solver reports failure we continue from its last iterate for up to 160 more iterations, reducing the relative finite difference step in the impact Jacobian from $10^{-5}$ to $10^{-7}$.

 Shoulder and elbow anchors have scales of 35 and 20\,mm, the racket center 180\,mm. For the strike cost we use $a_0=(0,15)$\,mm, $D_a=\mathrm{diag}(24,12)$\,mm, $\lambda_a=20$ and slip scale $s_T=5$\,m/s.

\paragraph{Image evidence.}
For $\rho(x)=2(\sqrt{1+\|x\|^2}-1)$ and pixel residual $e$, each elbow and wrist contributes $16[\rho(e/3)+0.1\|e/3\|^2]$ relative to the initial body projection. Each detected hoop center or handle end contributes $4\rho(e/5)$.

\paragraph{Arm direction.}
For initial and fitted bone directions $d_0,d$ we use $\norm{d-d_0}^2/[2\sin(5^\circ/2)]^2$. We require a valid elbow for the upper arm and both elbow and wrist for the forearm.

\paragraph{Torque weights.}
\Dyn{} alone adds the torque penalty. We use torque scales $T_j=(120,80,15\sqrt{2})$\,N\,m for shoulder, elbow and wrist, power $p=5$ and mean weight $\beta=3$. The torque penalty has weight $\lambda_\tau=200$. These scales set relative effort weights. We do not measure individual strength limits.

\paragraph{Motion weights.}
Let $Q_{ji}$ be local rotation $j$ at sample $i$, with step $h=2$\,ms and $U_i=Q_{i+1}Q_i^\top$ (joint indices omitted). We use the chordal rate $V_i=(Q_{i+1}-Q_i)/(\sqrt{2}h)$ and the skew increment $W_i=(U_i-U_i^\top)/(2\sqrt{2}h)$. Angular acceleration is $A_i=(W_{i+1}-W_i)/h$. For a sequence of matrices define
\[
 H(X)=\sum_j\big\langle\|X_{ji}\|_F^{10}\big\rangle_i^{1/5},
 \qquad M(X)=\sum_j\big\langle\|X_{ji}\|_F^2\big\rangle_i .
\]
With joint rate scales $s_j$ given below, the motion cost is
\[
 E_{\rm motion}=50H(V/s)+150b\,M(0.030\,\mathrm{s}\,A/s).
\]
We set $b=4$. Our stronger smoothing control uses $b=8$ without the torque penalty.

\paragraph{Joint motion and clearance.}
Relative rotations are compared with their initialized values using $0.5\norm{R-R_0}_F^2/(\pi/6)^2$ at the shoulder, elbow and wrist. Angular rate scales are 12\,rad/s at the clavicle and 30\,rad/s at each of the other three joints. These scales control regularization strength and do not impose actuator limits.
The soft limits on forearm twist and lateral deviation are $90^\circ$ and $15^\circ$. The clearance model penalizes shortfalls from 25\,mm with a 5\,mm scale. Body proxies are sampled every 4\,ms. In the local solver, shuttle clearance is sampled every 2\,ms from 20 to 180\,ms on either side of contact. These discrete tests leave gaps close to impact and cannot certify continuous nonpenetration.

For the local wrist rotation with angle $\theta$ in radians, the excursion cost sums $\mathrm{softplus}((\theta-79\pi/180+0.1)/0.02)^2$ over samples. The offset places the transition at about $73^\circ$. We assign axial twist to the forearm.

\paragraph{Wrist localization.}
Let $r$ be the unit ray from the input camera center to the initial wrist, and let $\delta$ be the fitted wrist position minus its initial position in meters. The wrist position penalty is
\[
  \frac{\|(I-rr^\top)\delta\|^2}{0.010^2}
  +\frac{(r^\top\delta)^2}{0.020^2}.
\]

The position prior is identical for \K{} and \Dyn{}. On EgoHumans a direction requires its defining landmarks to enter the image cost. In broadcast footage we use valid landmarks from the body fit. The body fit can use exposures omitted from the local cost.

\subsection{Variables across Evaluations}
Table~\ref{tab:variables} shows what each fit can change after initialization. Body translation has one degree of freedom along the horizontal viewing direction.
\par\smallskip\noindent\begin{minipage}{\columnwidth}
\captionof{table}{Variables optimized in addition to arm motion and string offsets. Translation moves the body along the viewing direction.}
\label{tab:variables}
\centering
\begin{tabular*}{\columnwidth}{@{\extracolsep{\fill}}lccc@{}}
\toprule
Experiment & Translation & Time & Contact position\\
\midrule
EgoHumans & Free & Free & Free\\
Professional singles & Free & Fixed & Fixed\\
Fixed shots & Fixed & Fixed & Fixed\\
\bottomrule
\end{tabular*}
\end{minipage}\par\smallskip
For EgoHumans we initialize the contact from the input view with three trial times and two positions per time. The initial flight fit includes a soft wrist-to-cork distance of 0.50\,m with scale 0.10\,m. The swing fit uses the fixed grip and the contact equations in its place. Both adjacent flights change with the contact. We penalize squared contact displacement with a scale of 0.1\,m. We bound time changes by 10\,ms from the single-view estimate, and coordinate and depth changes by 0.3\,m each. Cork reprojection uses a logarithmic loss at 6\,px. These bounds constrain changes from the initialization. They do not bound errors against other views.

For the two impact-constrained fits we evaluate the same spatial and velocity equations after optimization. At each event we map the estimated string offset into the world twice, holding the offset fixed and varying time by $\pm0.1$\,ms. Differentiating a moving closest point instead would include motion across the strings. Across the 183 fast forehands the maximum residuals across both methods were below $10^{-6}$\,m and $10^{-5}$\,m/s. These are numerical checks against the fitted flights.
\begin{figure*}[!t]
\centering
{\rmfamily\footnotesize $\bullet$ High contact ($\geq 2$ m)\qquad $\circ$ Lower contact\qquad Below diagonal: smaller error with Dyn\par}\smallskip
\includegraphics[width=\textwidth]{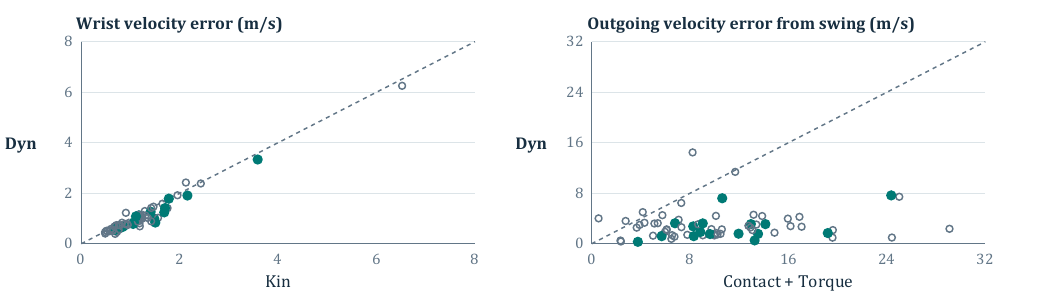}
\caption{Each point represents one of the 67 EgoHumans returns. Filled markers indicate 16 contacts at or above 2\,m. Open markers indicate lower contacts. Below the diagonal, \Dyn{} has smaller error. The left panel compares adding torque under the impact constraint. The right compares Contact + Torque and \Dyn{} using the same exposure times and slope estimator.}
\Description{Two paired plots show world wrist and outgoing shuttle errors. Most returns fall below the equality line.}
\label{appfig:comparison}
\end{figure*}
\section{Multiview Evaluation on EgoHumans}
\label{app:eval}
\subsection{Camera Selection and Screening}
We scanned 61 recordings. Sixty provided 799 event proposals. Suppressing proposals within one frame of a higher ranked event left 585. We retained 440 on the basis of wrist proximity (within 1\,m), a velocity change above 5\,m/s, at least three cameras on either side of contact, and temporal and fit support. Of these, 110 in 53 recordings passed the multiview stability screen.

The screen used two camera groups (1, 3, 5, 9, 11, 13, 14 and 2, 4, 6, 8, 10, 12, 15) and a shorter half-window (1.3 vs.\ 1.6 frames). It required at least two cameras on each side of impact in each group, agreement within 15\,cm in position and 0.25 frame in time, and outgoing velocity differences no greater than 10\,m/s. A change in speed of 10\,m/s or more under the shorter window, a time at the search boundary, or less than 0.4 frame of outgoing support also excluded an event. This multiview selection occurs before the comparison of monocular inputs. It limits the conclusions to events with measurable trajectories.

 We order the available detection cameras by identifier and take the first and middle views (01 or 02 and 08 or 09). Each view supplies a separate monocular input (Table~\ref{tab:selection}).

\begin{table}[h]
\caption{EgoHumans selection starts with 220 input windows from two camera layouts for each of 110 returns. A return can retain one or both windows.}
\label{tab:selection}
\centering
\begin{tabular*}{\columnwidth}{@{\extracolsep{\fill}}lrr@{}}
\toprule
Requirement & Removed & Remaining\\
\midrule
Input available & 28 & 192\\
Paired initial fits & 12 & 180\\
Common scoring support & 8 & 172\\
Usable multiview reference & 13 & 159\\
Single-view flight checks & 64 & 95\\
\bottomrule
\end{tabular*}
\end{table}

Eligible windows require successful initial fits with and without torque regularization and at least three shared velocity intervals. We score all methods on the same windows. The flight screen checks incoming and outgoing direction, net crossing and the median reprojection error on each side of contact and within six frames of it. Each median must be finite and at most 18\,px. A crossing height below 1.52\,m is flagged. This procedure favors shots with trackable flights. 

\subsection{Reference Construction}
We exclude both input cameras and the camera used for initial timing from the multiview body reference. The same exclusions apply to the shuttle reference. Clock estimation uses samples outside a ten-frame margin around the event. We interpolate joints to common times before robust triangulation. The synchronized observation buffer spans six frames on each side. A local fit uses two straight flight segments meeting at the estimated contact time, with a half-window of 1.6 frames (80\,ms). We use the outgoing slope as the reference velocity. The slope summarizes motion over the available exposures and can differ from instantaneous exit velocity under drag.

The reference contact time sets the evaluation window. The arm comparison uses 552 adjacent intervals at 20\,Hz within frames $-4$ through $+3$ around the reference event. Some single-view poses interpolate across missing observations. For wrist position $w$ and shoulder position $s$ define
\[
  v_i=\frac{(w_{i+1}-s_{i+1})-(w_i-s_i)}{t_{i+1}-t_i}.
\]
We average $\|v_i-v_i^*\|$ over intervals, then layouts, then returns. World wrist velocity omits $s$. Paired intervals use 4,000 recording resamples unless specified otherwise.

\begin{table*}[t]
\caption{Relative 3D velocity errors on EgoHumans. We subtract the velocity of the second joint from that of the first before computing each error. The returns and exposures match Table~\ref{tab:ego}.}
\label{tab:armvel}
\centering
\setlength{\tabcolsep}{2pt}\begin{tabular*}{\textwidth}{@{\extracolsep{\fill}}lrrrrrr@{}}
\toprule
&\multicolumn{3}{c}{All returns ($n=67$)}&\multicolumn{3}{c}{High contacts ($n=16$)}\\
\cmidrule(lr){2-4}\cmidrule(lr){5-7}
Fit & \metrichead{Elbow (m/s)}{rel. to shoulder} & \metrichead{Wrist (m/s)}{rel. to elbow} & \metrichead{Wrist (m/s)}{rel. to shoulder} & \metrichead{Elbow (m/s)}{rel. to shoulder} & \metrichead{Wrist (m/s)}{rel. to elbow} & \metrichead{Wrist (m/s)}{rel. to shoulder}\\
\midrule
Monocular fit (\Body) & \textbf{0.528} & 0.785 & \textbf{0.928} & 0.680 & 0.903 & 1.072\\
Contact Only & 0.561 & 0.818 & 1.026 & \textbf{0.660} & 0.903 & 1.107\\
Contact + Torque & 0.555 & 0.786 & 0.958 & 0.675 & 0.890 & 1.084\\
\midrule
Impact-Constrained (\K) & 0.582 & 0.855 & 1.089 & 0.678 & 0.993 & 1.230\\
Ours (\Dyn) & 0.562 & \textbf{0.777} & 0.942 & 0.667 & \textbf{0.881} & \textbf{1.041}\\
\bottomrule
\end{tabular*}
\end{table*}

\paragraph{Relative joint velocities.}
Let $\bvec v_S,\bvec v_E,\bvec v_W$ denote shoulder, elbow and wrist velocities. The wrist motion relative to the shoulder decomposes as
\[
 \bvec v_W-\bvec v_S =
 (\bvec v_E-\bvec v_S)+(\bvec v_W-\bvec v_E).
\]
The two vector contributions can reinforce or cancel each other, so their error magnitudes do not add. Across all 67 returns, adding the torque penalty to \K{} reduces wrist velocity error by 9.1\% relative to the elbow and 13.5\% relative to the shoulder (Table~\ref{tab:armvel}). Elbow velocity error relative to the shoulder falls by 3.4\% and remains above \Body{}.

\subsection{Shuttle and Wrist Errors}

Figure~\ref{appfig:comparison} compares the effects of torque on wrist motion and impact on shot reproduction. We estimate outgoing velocity from the flight fitted to the images and from the swing using the impact model. Table~\ref{tab:corkerror} compares the underlying fits in image and court coordinates.

\begin{table}[h]
\caption{Cork localization on 67 returns. Reprojection averages the median reprojection residual in each window. The last two columns summarize 3D distance to the multiview contact point after averaging the layouts of each return.}
\label{tab:corkerror}
\centering
\setlength{\tabcolsep}{2pt}\begin{tabular*}{\columnwidth}{@{\extracolsep{\fill}}lrrr@{}}
\toprule
Method & \metrichead{Reprojection}{(px)} & \metrichead{3D mean}{(mm)} & \metrichead{3D median}{(mm)}\\
\midrule
\Geo{} & 5.90 & 289 & 212\\
Contact + Torque & 6.42 & 292 & 222\\
\K{} & 8.74 & 301 & 215\\
\Dyn{} & 9.73 & 296 & 216\\
\bottomrule
\end{tabular*}
\end{table}
On high contacts the mean position error increases from 179\,mm with Contact + Torque to 224\,mm with \Dyn{}. Within the impact-constrained pair, the torque penalty increases the input residual from 8.48 to 9.76\,px on lower contacts and from 9.58 to 9.61\,px on high contacts.

\paragraph{Velocity at the time scale of the reference.}
The instantaneous velocity at separation and a slope fitted over several exposures have different meanings under drag. For each candidate we integrate the incoming and outgoing flights back and forward from contact with $L=4.6$\,m. We evaluate the resulting positions at the reference observation times. We reuse the reference viewing rays, knot time and final robust weights to estimate the slopes of two joined line segments. Only the right-hand side of the linear fit changes. These reference quantities enter evaluation only.

\begin{table}[h]
\centering
\caption{Outgoing velocity errors in m/s on 67 returns. Flight uses the image fit. Swing uses the incoming flight and reconstructed racket motion. Both use the same slope estimator. The absolute clock retains timing error. Relative time aligns the two contact events before sampling.}
\label{tab:clock}\setlength{\tabcolsep}{2pt}
\begin{tabular*}{\columnwidth}{@{\extracolsep{\fill}}lrrrr@{}}
\toprule
&\multicolumn{2}{c}{Absolute clock}&\multicolumn{2}{c}{Relative time}\\
\cmidrule(lr){2-3}\cmidrule(lr){4-5}
Method & \metrichead{Flight}{(m/s)} & \metrichead{Swing}{(m/s)} & \metrichead{Flight}{(m/s)} & \metrichead{Swing}{(m/s)}\\
\midrule
\Geo{} & 2.88 & 10.15 & 3.09 & 10.68\\
Contact + Torque & 2.89 & 10.37 & 3.12 & 10.93\\
\K{} & 2.87 & 2.87 & 3.04 & 3.04\\
\Dyn{} & 2.95 & 2.95 & 3.03 & 3.03\\
\bottomrule
\end{tabular*}
\end{table}
Both geometric fits show a gap between the flight and swing estimates under either clock. Aligning contact times reverses the small difference between \K{} and \Dyn{} (Table~\ref{tab:clock}).

\begin{figure*}[!t]
\centering
\includegraphics[width=\textwidth]{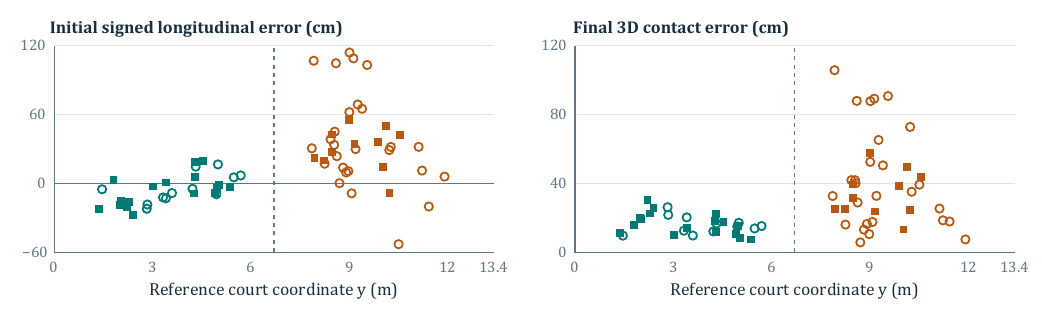}
\caption{EgoHumans contact estimates by court location. Each point is a return. The dashed line marks the net. Circles have one eligible input layout and squares have two. Left, signed difference in the longitudinal court coordinate between the initial monocular fit and the multiview estimate. Right, Euclidean contact position error for \Dyn{}.}
\Description{Large positive initial longitudinal discrepancies and large final contact errors occur mainly on the half with larger court coordinates.}
\label{fig:location}
\end{figure*}

\paragraph{Player coverage.}
The four players contribute 17, 13, 19 and 18 returns. The corresponding reductions in wrist velocity error from \K{} to \Dyn{} are 0.158, 0.097, 0.162 and 0.171\,m/s.

\paragraph{Effect of the impact constraint.}
All four fits converged on all 95 windows. Torque regularization reduced wrist velocity error more with impact than with geometric contact alone on 57 of 67 returns. The additional reduction averaged 0.097\,m/s (95\% interval $[0.055,0.146]$, 100,000 resamples of 40 recordings). With torque regularization, enforcing impact reduced outgoing velocity error by 7.42\,m/s (95\% interval 6.07--8.87). We retain three geometric fits without positive approach speed, two without torque and one with torque.

\paragraph{Impact law and swing selection.}
We repeated the local optimization under three impact laws, each with and without the torque penalty. We held the initialization and racket side from the full model fixed across all six fits. We refined the flights on EgoHumans and fixed them on professional forehands. All six fits converged for all 95 EgoHumans windows and 56 fast forehands in the tuning split.

\begin{table*}[t]
\centering
\caption{Effect of the impact law. The first two pairs give wrist velocity error and outgoing shuttle velocity error computed from the swing. We average EgoHumans results per return and professional results per rally in the tuning split. The three professional measurements use the same tracking exposures across all six fits.}
\label{tab:laws}
\setlength{\tabcolsep}{2pt}\begin{tabular*}{\textwidth}{@{\extracolsep{\fill}}lrrrrrrrrrr@{}}
\toprule
&\multicolumn{4}{c}{EgoHumans (67 returns) $\downarrow$}&\multicolumn{6}{c}{Fast forehands (tuning) $\downarrow$}\\
\cmidrule(lr){2-5}\cmidrule(lr){6-11}
&\multicolumn{2}{c}{Wrist error (m/s)}&\multicolumn{2}{c}{From swing (m/s)}&\multicolumn{2}{c}{Center (px, $n{=}47$)}&\multicolumn{2}{c}{Displ. (px/frame, $n{=}34$)}&\multicolumn{2}{c}{Shaft ($^\circ$, $n{=}46$)}\\
Impact law &\K{}&\Dyn{}&\K{}&\Dyn{}&\K{}&\Dyn{}&\K{}&\Dyn{}&\K{}&\Dyn{}\\
\midrule
Constant restitution &1.267&1.079&2.84&3.00&102.81&83.78&67.24&48.04&29.50&22.31\\
Physical model &1.219&1.074&2.90&2.93&102.39&82.18&66.65&47.09&28.46&21.99\\
Physical model + residual &1.227&1.076&2.87&2.95&102.47&81.46&66.60&46.72&28.71&21.84\\
\bottomrule
\end{tabular*}
\end{table*}
Under each law, the torque penalty reduced wrist velocity error on 15 of 16 high contacts. On all 67 returns it also slightly increased mean outgoing velocity error from the swing (Table~\ref{tab:laws}). With torque, adding the learned correction changed mean wrist velocity error by only $0.002$\,m/s. On fast forehands, the corresponding change in projected racket displacement error was $-0.37$\,px/frame. The learned residual reduced optical path error but had little effect on wrist velocity error.

\subsection{Contact Localization by Court Half}
\label{app:location}
We examined contact locations after observing the spread in 3D errors. We group the original 67 returns by the multiview contact coordinate $y$ along the court, with the net at $6.7$\,m. The initial fit assigns every return to the same half as the reference. In the 12 recordings with returns in both halves, 11 have larger mean errors for \Dyn{} on the half with larger $y$.

\begin{table}[h]
\centering
\caption{Contact position error (mm) and world wrist velocity error (m/s) by half. Low and high $y$ refer to court position, independent of contact height.}
\label{tab:half}
\begin{tabular*}{\columnwidth}{@{\extracolsep{\fill}}llrrr@{}}
\toprule
Error $\downarrow$ & Court half & \Geo{} & \K{} & \Dyn{}\\
\midrule
Contact (mm) & Low $y$ (29) & 163 & 160 & 161\\
 & High $y$ (38) & 385 & 409 & 399\\
Wrist (m/s) & Low $y$ & 1.040 & 1.135 & 0.954\\
 & High $y$ & 1.218 & 1.298 & 1.169\\
\bottomrule
\end{tabular*}
\end{table}

\paragraph{Before swing fitting.}
The mean signed longitudinal difference from the multiview estimate is $-53$\,mm on the low-$y$ half and $+355$\,mm on the high-$y$ half (Fig.~\ref{fig:location}). Mean absolute height differences are 30 and 39\,mm. Of the seven largest final contact errors, five have an initial longitudinal discrepancy over 1\,m. In 32 of 95 windows the longitudinal difference exceeds the solver's 0.3\,m bound. Only four \Dyn{} solutions reach the longitudinal bound. Both the initial estimate and the costs within the feasible region affect the result.

To test sensitivity to depth initialization, we replaced one of two spatial seeds at each of three candidate times. We intersected the viewing ray with a sphere centered at the wrist, using the distance from the wrist to the preferred contact point $\bvec a_0$ under the fixed grip (0.581\,m). We chose the intersection closest to the neutral forearm angle, or the closest point on the ray if no intersection existed. With the same objective and solve budget, mean contact error changed from 296 to 285\,mm across 67 returns, while outgoing velocity error from the swing rose from 2.95 to 3.14\,m/s. We retain the original initialization.

For an initial coordinate $y_0$ and reference $y^*$, every feasible solution satisfies
\[
  \|\bvec b-\bvec b^*\|\geq
  \max(0,|y_0-y^*|-0.3\,\mathrm{m}).
\]
The bound is positive in at least one layout for 26 returns. Averaging it in the same order as the contact errors gives 96\,mm. This is a lower bound for the fixed initialization and reference, not an estimate of the possible error reduction from relaxing the solver.

\paragraph{Depth and contact time.}
The first flight fit, which already includes a soft wrist-to-cork distance, has mean 3D errors of 156 and 427\,mm across the halves. The joint initialization gives 150 and 419\,mm. The final absolute components along the viewing ray to the reference point average 122 and 363\,mm. Comparing the predicted shuttle at the reference contact time to the reference point changes the overall discrepancy from 296 to 259\,mm. Sampling the reference trajectory at the predicted time instead gives 342\,mm. These comparisons depend on the slopes of different flight segments and do not yield an additive timing correction.

\paragraph{Depth sensitivity in the input view.}
We moved the fitted contact point 10\,mm along the viewing ray toward the reference depth, keeping the contact time and the other ends of both flights fixed. We solved for the new flight velocities and measured the change in projected cork position, taking a median over frames and then over windows. Across the 49 far windows, the median shift was 0.044\,px along the ray versus 0.875\,px for a horizontal step perpendicular to the ray. The corresponding shifts in the 46 near windows were 0.186 and 0.906\,px. This measures local image sensitivity with no refit of the arm.

\subsection{Input Coverage and Reference Sensitivity}
Each of the seven largest errors occurs on a return with only one eligible layout. When we restrict the comparison to the 28 returns with two layouts, the mean \Dyn{} errors are 164 and 338\,mm across the halves. Adding torque changes the per-return position error by a median absolute amount of 12\,mm. Wrist velocity errors decrease on both halves (Table~\ref{tab:half}). Position and velocity need not track one another because differencing removes a constant spatial offset.

\paragraph{Sensitivity to flight screening.}
Of 159 windows before flight screening (Table~\ref{tab:selection}), 158 yield paired fits for 99 returns. One \K{} fit fails the impact tolerance. With torque regularization, wrist velocity error drops from 1.443 to 1.258\,\ms{} (91 of 99 returns improve, mean reduction 0.185, 95\% interval $[0.142,0.239]$). Outgoing velocity error changes little (4.71 to 4.67\,\ms{}). For \Dyn{}, this error averages 6.67\,\ms{} on the 63 excluded windows with paired fits and 2.95\,\ms{} on the 95 retained windows.

\paragraph{Timing and multiview support.}
We re-estimated camera offsets for all 67 returns, excluding the two input cameras, the timing camera and camera 7, and omitting the 21 frames centered on the proposed hit. The median change in the reconstructed contact point was 6.4\,mm (maximum 50.1\,mm). Changing the fit half-window from 1.6 to 1.3 or 1.9 frames moved the point by medians of 19.5 and 12.7\,mm. Reconstructing from each of two disjoint camera groups alone gave median changes of 40.8 and 47.7\,mm relative to the pooled estimate.

\paragraph{Sensitivity to the reference cameras.}
Including the input and timing cameras shifts the 67 reference contact points by 18.5\,mm on average. Both reconstructions share calibration and a trajectory model, so this comparison cannot reveal biases common to both.

\section{Evaluation on Professional Matches}
\label{app:tv}
\subsection{Rally Selection and Camera Timing}
We use seven singles matches from CCTV coverage of the 2026 China Masters. The tuning split has 393 returns from 15 men’s and 15 women’s singles rallies. We corrected the start or end of two clips. The broadcast camera provides the solver input. The fixed side camera and two tracking cameras provide additional observations at 25\,Hz. The tracking images contribute to evaluation and camera calibration. We did not optimize the swings against their racket detections.

We express each tracking exposure $i$ on the broadcast clock as $(i-\delta)/25$ seconds, with $\delta$ in frames. The synchronization procedure matches body landmarks across views, excluding elbows and wrists. It searches offsets within 1.5 frames on a 0.025-frame grid using angular alignment on faster moving landmarks. The calibration procedure uses other rallies in the same match to estimate a common phase when available. For two matches with a single tuning rally, we estimate its offset from the same body landmarks in that rally. We use time-varying tracking camera orientation and zoom, with no image translation to align a prediction to the player. The side view is kept at its nominal timing. For the three-view arm reference we fit a shared SMPL pose sequence with fixed shape to projections of 512 surface points. We require support in both auxiliary cameras for each scored interval.

\paragraph{Racket measurements.}
Each tracking camera follows one player. In the hitter's view we rank detections by confidence and take the first whose handle lies within half a torso length of the hitting wrist and no closer to the other wrist. We average four rim landmarks for the center and require both center and handle in frame to score direction. Each comparison uses the same exposures across methods.

For an in-frame center detection $c_i$ and projection $\hat c_i$, define $e_i=\hat c_i-c_i$. Position error is $\|e_i\|$. Displacement error is $\|e_i-e_{i-1}\|$ with both exposures inside the 240\,ms window. It includes changes in apparent motion due to camera motion. The shaft angle is measured between directed handle-to-center vectors. A short projected shaft can give a large angular change from a small endpoint displacement.

\paragraph{Coverage.}
Among 56 fast forehands in the tuning split, 47 have a detectable center, 34 have consecutive centers and 46 have a shaft direction. Each metric uses identical exposures across methods.

\begin{figure*}[!t]
\centering
{\rmfamily\footnotesize \textcolor{gray}{Dotted: Body}\qquad \textcolor[HTML]{BC510F}{Dashed: Kin}\qquad \textcolor[HTML]{007567}{Solid: Dyn}\qquad 0 ms = contact\par}\smallskip
\includegraphics[width=.84\textwidth]{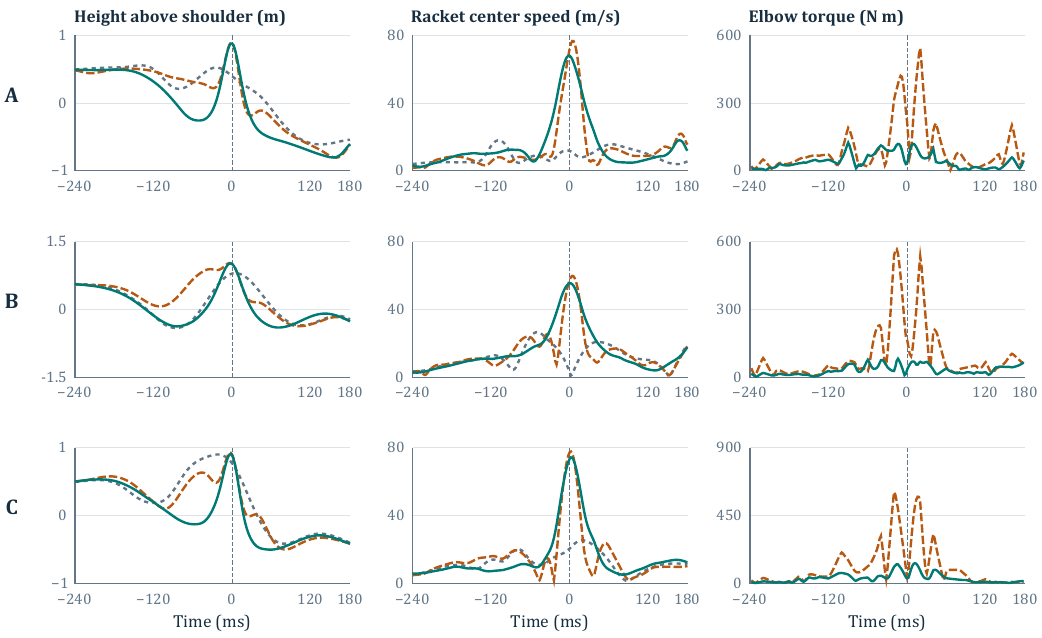}
\caption{Three fixed shots at estimated exit speeds of (A) 103.4, (B) 84.3 and (C) 97.9\,m/s. Dotted gray shows \Body{}, dashed orange \K{} and solid green \Dyn{}. The vertical line marks contact. Left, racket center height relative to the shoulder. Middle, racket center speed. Right, estimated elbow torque excluding the impact impulse.}
\Description{Plots through contact showing the approach and follow-through, with different timings of the peak elbow torque.}
\label{appfig:motion}
\end{figure*}
\paragraph{Sensitivity of the inferred impact state.}
We compare the three torque-regularized fits in Table~\ref{tab:laws}. Table~\ref{tab:contactspread} summarizes the differences at contact. We compare velocities at each fit's own struck point. For forearm twist we take the axial component of the relative rotation between the two elbow-local forearm frames by swing--twist decomposition.
\par\smallskip\noindent\begin{minipage}{\columnwidth}
\captionof{table}{Sensitivity to the impact law for 56 fast forehands. Each stroke contributes the largest difference between any two of the three fits.}
\label{tab:contactspread}
\centering
\begin{tabular}{@{}lrr@{}}
\toprule
Difference at contact & Median & 95th percentile\\
\midrule
String velocity vector (m/s) & 6.05 & 12.41\\
Normal approach speed (m/s) & 3.67 & 8.57\\
Racket normal ($^\circ$) & 9.95 & 18.45\\
String offset (mm) & 8.73 & 26.63\\
Forearm twist ($^\circ$) & 5.27 & 16.78\\
\bottomrule
\end{tabular}
\end{minipage}\par\smallskip
Comparing only the physical model and its learned correction gives median differences of 1.20\,m/s in string velocity and $1.10^\circ$ in normal direction. Agreement in the preparation frames does not uniquely determine the contact state.

\paragraph{Approach to contact.}
For each fast forehand in the tuning split we take the nearest exposure within 20\,ms of each target time. Table~\ref{tab:nearhit} gives paired errors for \K{} and \Dyn{}, with equal weight per rally.
\par\smallskip\noindent\begin{minipage}{\columnwidth}
\captionof{table}{Tracking errors near contact for fast forehands. Each $n$ counts returns with detections at the indicated time.}
\label{tab:nearhit}
\centering
\begin{tabular}{@{}lrrrrrr@{}}
\toprule
&\multicolumn{3}{c}{Center (px) $\downarrow$}&\multicolumn{3}{c}{Shaft ($^\circ$) $\downarrow$}\\
Time (ms) & $n$ & \K{} & \Dyn{} & $n$ & \K{} & \Dyn{}\\
\midrule
$-80$ &16&103.65&53.36&14&39.11&8.62\\
$-40$ &11&94.77&50.57&7&56.51&7.09\\
$0$ &7&48.52&46.87&3&20.94&20.07\\
\bottomrule
\end{tabular}
\end{minipage}\par\smallskip
For the full 240\,ms window, shifting the reconstruction by $-10$ and $+10$\,ms on the same 62 exposure pairs changed the reduction in displacement error from 19.9 to 17.6 and 18.8\,px/frame, respectively. Only two returns have a center at all three times. Shifting the reconstruction by either $-10$ or $+10$\,ms preserved the ordering at both earlier times but reversed the shaft ranking at contact. The two auxiliary cameras yielded no paired 3D center within 80\,ms of these contacts.

\subsection{Rally and Match Weighting}
All four fits converged on the 56 fast tuning forehands with the same starting states, racket sides and flights. We pair the four errors within each rally to estimate how much more torque regularization reduces displacement error under impact than under geometric contact. Weighting matches equally gives an additional reduction of 6.64\,px/frame (95\% interval $[0.68,12.49]$ over all $6^6$ ordered match resamples).

Two matches account for 26 of the 34 fast forehands with displacement scores. Averaging rally means within matches and then weighting matches equally (Table~\ref{tab:matches}) changes the reduction from \K{} to \Dyn{} from 29.9\% to 17.8\% ($9.51$\,px/frame, 95\% interval $[-4.42,21.53]$). Error falls in 14 of 16 rallies and five of six matches. Among the other 337 returns, 178 have consecutive detections. Their rally-weighted error falls from 41.30 to 36.59\,px/frame ($[1.69,8.05]$ for the reduction).

\begin{table}[h]
\centering
\caption{Fast forehands in the tuning split with equal match weights. The counts are the numbers of contributing rallies. Smoother doubles the acceleration weight in \K{}.}
\label{tab:matches}
\begin{tabular*}{\columnwidth}{@{\extracolsep{\fill}}lrrrr@{}}
\toprule
Error $\downarrow$ & Rallies & \K{} & Smoother & \Dyn{}\\
\midrule
Position (px) & 19 & 105.78 & 104.13 & 85.19\\
Displ. (px/frame) & 16 & 53.28 & 53.07 & 43.78\\
Shaft ($^\circ$) & 19 & 23.71 & 23.53 & 18.97\\
\bottomrule
\end{tabular*}
\end{table}

\subsection{Evaluation on Held-Out Rallies}
\label{app:new}
The sampling pool contains 466 of 532 singles clips after excluding 61 used during development and five overlapping demonstrations. Within each match, we sorted the remaining identifiers by a seeded hash and took the first six. We fixed the list, solver and scoring protocol before evaluation. We estimated tracking-camera time offsets from other rallies in the same match. We retain all 42 sampled clips when reporting reconstruction coverage.

Reconstruction yielded 290 returns in 31 of 42 rallies, with 289 paired fits. The remaining 11 clips failed at body scale estimation (1), event segmentation (6), flight or contact checks (3) or a numerical consistency check (1). All four variants converged for all 38 fast forehands. Our primary comparison uses 49 consecutive frame pairs across 27 of these strokes in 15 rallies from six matches. We averaged frame pairs within returns and returns within rallies. Paired intervals use 4,000 bootstrap resamples of rallies or, for equal match weights, matches.

For fast forehands, the displacement reduction from \K{} to \Dyn{} was 21.7\,px/frame with equal rally weights (95\% interval $[7.9,34.3]$) and 18.5 with equal match weights ($[9.8,25.5]$). Error fell in 13 of 15 rallies and five of six matches. The two fits had similar wrist errors (51.4 and 51.0\,px on 37 fast forehands). Across all 156 returns with consecutive racket detections, the displacement reduction was 6.7\,px/frame ($[1.5,10.9]$).

\subsection{Motion and Image Constraints}

Table~\ref{tab:smooth} compares two alternatives to the torque penalty. Smoother doubles the weight on mean squared angular acceleration in \K{}. Peak keeps the original penalty and substitutes local angular acceleration for torque in both load terms, normalized by $3{,}000$\,rad/s$^2$. We use adjacent 2\,ms samples for the shoulder, elbow and wrist. We chose the scale from 330, 1,000 and 3,000 on 41 fast forehands in 22 rallies by proximity to the mean squared acceleration of \Dyn{}. Even the closest setting produced smoother motion ($0.56$ versus $0.79$ million rad$^2$/s$^4$, summed across joints). This compares penalty shapes without matching the resulting accelerations exactly.

For comparison, attaching the racket directly to \Body{} on the tuning split in Table~\ref{tab:professional} gives center displacement, position and shaft direction errors of 44.8\,px/frame, 103.1\,px and $44.05^\circ$ across speeds and 67.9\,px/frame, 102.0\,px and $36.98^\circ$ on fast forehands.

Across speeds, Peak and \Dyn{} give 43.65 and 37.71\,px/frame on 212 returns. On the eight rallies outside scale selection, the corresponding errors are 39.82 and 35.47 (38 returns, 95\% reduction interval $[0.93,7.66]$).

\begin{table}[ht]
\centering
\caption{Tracking errors on fast forehands in the tuning split. All methods use the same returns within each row. Peak penalizes both large and sustained angular accelerations.}
\label{tab:smooth}
\begin{tabular*}{\columnwidth}{@{\extracolsep{\fill}}lrrrr@{}}
\toprule
Error $\downarrow$ & $n$ & Smoother & Peak & \Dyn{}\\
\midrule
Position (px) & 47 & 100.86 & 101.82 & 81.46\\
Displ. (px/frame) & 34 & 64.96 & 66.08 & 46.72\\
Shaft ($^\circ$) & 46 & 28.27 & 28.26 & 21.84\\
\bottomrule
\end{tabular*}
\end{table}

\paragraph{Wrist position prior.}
Table~\ref{tab:ray} varies the wrist anchor on fast tuning forehands. We score wrists on exposures omitted from the local image cost in the last 100\,ms (52 returns) and displacement over 240\,ms (34 returns). Relative to the isotropic 20\,mm setting, the directional prior changes displacement error by $+0.74$\,px/frame (95\% interval $[-0.53,2.04]$).

\begin{table}[h]
\centering
\caption{Wrist position scales in mm. Input wrist error is in pixels. Racket displacement error is in pixels per frame in a separate view.}
\label{tab:ray}
\begin{tabular*}{\columnwidth}{@{\extracolsep{\fill}}rrrr@{}}
\toprule
\shortstack[r]{Across ray\\(mm)} & \shortstack[r]{Along ray\\(mm)} & \metrichead{Wrist error}{(px)} & \metrichead{Racket displ.}{(px/frame)}\\
\midrule
20 & 20 & 6.35 & 45.98\\
10 & 10 & 4.82 & 49.28\\
10 & 20 & 4.60 & 46.72\\
\bottomrule
\end{tabular*}
\end{table}

\paragraph{Wrist motion across views.}
For the wrist comparison we pair the nearest exposures within 100\,ms before contact (754 pairs, 365 returns, mean separation 8.8\,ms). Adding the torque penalty increases input wrist error from 1.92 to 2.80\,px while tracking error changes from 53.54 to 52.26\,px. For the 51 fast returns with support, wrist error relative to the shoulder falls from 35.99 to 30.14\,px in the tracking view. Shifting the prediction by $\pm10$\,ms changes the reduction to 2.61 and 7.27\,px. For 271 tuning returns with a three-view fit including the input view, wrist velocity error falls from 0.674 to 0.611\,\ms{} relative to the elbow and from 0.934 to 0.822\,\ms{} relative to the shoulder.

\paragraph{Racket position during acceleration.}
Figure~\ref{fig:camera} shows tuning rallies with 7--19\,ms between input and tracking exposures. In the backhand example, nearly identical wrist projections accompany a horizontal shaft with \K{} and a downward tilt with \Dyn{}.

\section{Swing Trajectories at Fixed Shot Conditions}
\label{app:fixed}
The fitted shuttle exit speeds on fast forehands range from 50.2 to 122.3\,m/s (median 71.5). The optical evaluation instead groups strikes by relative approach speed along the string normal. For each return we use the same contact target and initial arm state for \K{} and \Dyn{}. The initial pose anchors remain in the cost and the arm can move away from them. We compute the load of both solutions with the same mass model.

\begin{figure*}[!t]
\centering
\includegraphics[width=.88\textwidth]{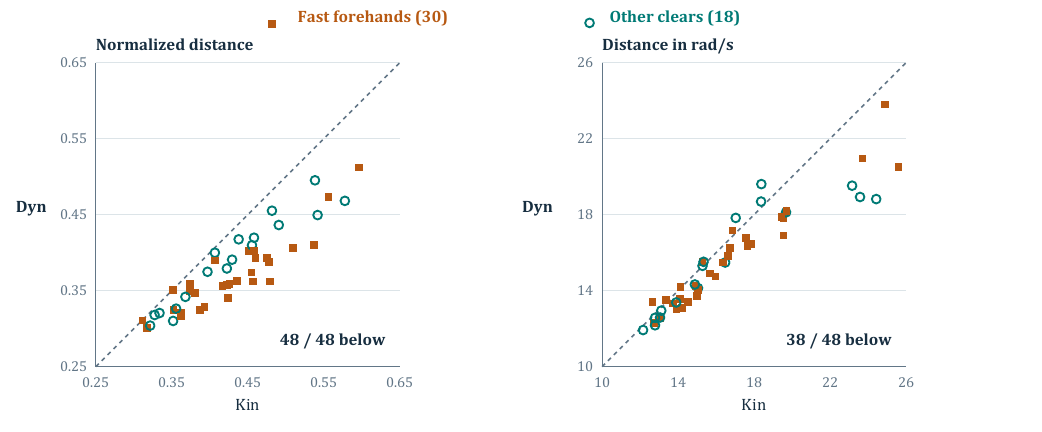}
\caption{Distance to recorded clears for each of 48 returns. Filled squares mark the 30 fast forehands and open circles the remaining 18 clears. The diagonal marks equal distance. The left plot normalizes all segments together within each swing. The right retains angular velocity magnitude and recomputes the matches.}
\Description{The normalized distances fall below equality for all 48 returns. Ten returns lie above equality with absolute angular velocity.}
\label{appfig:transfer}
\end{figure*}
\paragraph{Path length and elbow torque.}
We sum 2\,ms center displacements over the last 150\,ms. In Fig.~\ref{appfig:motion}A the path length increases by 0.97\,m with the torque penalty. The elbow torque peaks earlier, and the center reaches 68.0\,m/s at impact compared with 72.1\,m/s under \K{}. The speed difference is compatible with the same shot because the string offset, racket orientation and angular velocity can differ.

In B the path increases from 2.71 to 3.00\,m, while the elbow peaks occur within 2\,ms of one another. In C the path shortens from 2.87 to 2.56\,m and the peak moves from 20\,ms before impact to 12\,ms after. These examples illustrate different solutions under the same objective. We impose no target path length or order of peak joint speeds.

\paragraph{Typical and extreme estimates.}
The medians of peak shoulder, elbow and wrist torques over 183 fast forehands are 713, 351 and 94\,N\,m for \K{} and 133, 70 and 29\,N\,m for \Dyn{}. The largest shoulder estimate under \K{} exceeds 2,000\,N\,m. Such values arise in fitted trajectories with large accelerations. The estimates include follow-through and are model dependent.

\section{Comparison with Recorded Clears}
\label{app:clear}

\paragraph{Clear selection.}
Both flight endpoints must lie within $6.7/3$\,m of their respective baselines or deeper, with an apex of at least 4\,m before the next contact or landing. We exclude net truncations. We require palm-side contact above the head. The 48 qualifying clears span 24 recordings. We apply the same fast forehand definition as in Sec.~\ref{sec:proshots}.

\paragraph{Recorded clears.} We retained 860 of 913 forehand clears from the six players whose clears the coaches rated as expert \citep{multisense}.
We search for peak hand angular speed within 80\,ms of impact for broadcast swings and within 80\,ms of peak wrist speed relative to the pelvis for the motion capture library. We sample from 160\,ms before to 80\,ms after that peak at 16\,ms intervals. The 16 pose times give 15 angular velocity vectors per segment. Each interval is labeled by its midpoint, from $-152$ to $+72$\,ms. Under a reflection $M$, an angular velocity transforms as $\det(M)M\omega$.

\paragraph{Whole-arm distance.}
We concatenate the three angular velocity vectors into $x_i$ at each of $N=15$ time samples. For the normalized comparison we divide the entire sequence by $(\sum_i\|x_i\|^2/N)^{1/2}$. We align clears $a$ and $b$ within two samples (32\,ms), minimizing the sum of squared vector differences with weight two for diagonal steps and one otherwise. Dividing this cost by $2N$ and averaging over the three segments gives $C(a,b)$. For each player $p$, we select the five clears $\mathcal N_p(a)$ with the smallest discrepancies. The distance for one reconstructed clear is
\[
 D(a)=\left[\frac{1}{6}\sum_{p=1}^{6}\frac{1}{5}
               \sum_{b\in\mathcal N_p(a)}C(a,b)\right]^{1/2}.
\]

Table~\ref{tab:transfer} selects neighbors separately for each fit. To draw a common reference in Fig.~\ref{fig:coordination}, we match both normalized fits to each recorded clear along one path, ranking by their mean cost. The curves show the original timing relative to the hand peak.

\paragraph{Sensitivity to timing and scale.}
Figure~\ref{appfig:transfer} compares the 48 clears with and without normalization. Without normalization, upper-arm, forearm and hand distances change from 12.33, 17.34 and 19.36 to 12.13, 16.01 and 18.07\,rad/s. Removing the first and last velocity samples changes the number of improved upper-arm trajectories from 20 to 31 of 48 before normalization. With normalization, 46 improve in either window.

\paragraph{Sampling uncertainty.}
Table~\ref{tab:clearsplit} separates fast forehands from other clears. We resample the 24 source recordings 4,000 times. Each draw retains all clears in each sampled recording and pairs methods on the same clears. The relative reduction $1-\bar D_{\mathrm{Dyn}}/\bar D_{\mathrm{Kin}}$ has a 95\% percentile interval of 10.1--14.2\% with normalization and 4.0--8.0\% without it. These intervals condition on the six reference players.

\begin{table}[h]
\caption{Whole-arm DTW distance to recorded clears. Unscaled distances retain angular speed.}
\label{tab:clearsplit}
\centering
\begin{tabular*}{\columnwidth}{@{\extracolsep{\fill}}llrrr@{}}
\toprule
DTW $\downarrow$ & Clears & \Body{} & \K{} & \Dyn{}\\
\midrule
Normalized & Fast (30) & 0.478 & 0.428 & 0.368\\
 & Other (18) & 0.461 & 0.427 & 0.390\\
Unscaled (rad/s) & Fast (30) & 16.57 & 16.68 & 15.66\\
 & Other (18) & 16.42 & 16.63 & 15.66\\
\bottomrule
\end{tabular*}
\end{table}

Across 48 local fits, wrist RMSE rises from 2.44 to 3.39\,px on exposures omitted from the swing fit but available to the initial body fit. Shoulder intersections, including armpit folds, occur in 28 and 34 fits respectively.

\section{Whole-rally Reconstruction}
\label{app:play}

Our 110 clips span 45 recordings (90 clips from TrackNetV2, 18 from FineBadminton-20K and two from RacketVision). Eighty end at landing and 30 at the net. Review included two striking-side corrections, service corrections and 12 manual racket centers in two windows of one rally. Reclassifying the first hit of a clip starting mid-rally changes 110 serves and 1,196 returns in local evaluation to 109 serves and 1,197 returns in playback.

\paragraph{Blending and timing.}
We blend local swings on $\mathrm{SO}(3)$ and retry motions flagged for joint limits or shoulder folds on the same racket side. The median initial solve takes 6.65\,s per return, excluding perception, flight fitting, retries and blending.

After normalized linear interpolation of the 120\,Hz quaternions in a common hemisphere, the maximum joint discrepancy is $0.48^\circ$ at entry and $0.26^\circ$ at exit. One clip has an $86^\circ$ jump at the non-playing elbow before the serve window.

\subsection{Swing Motion After Assembly}
\label{app:assembled}
\begin{figure*}[p]
\centering
{\rmfamily\footnotesize \textcolor[HTML]{906200}{\textbf{Incoming} $\longrightarrow$}\,\textbf{Contact}\,\textcolor[HTML]{2461A3}{$\longrightarrow$ \textbf{Outgoing}}\qquad \textcolor[HTML]{007B84}{\textbf{Racket center path}}\par}\smallskip
\includegraphics[width=.88\textwidth]{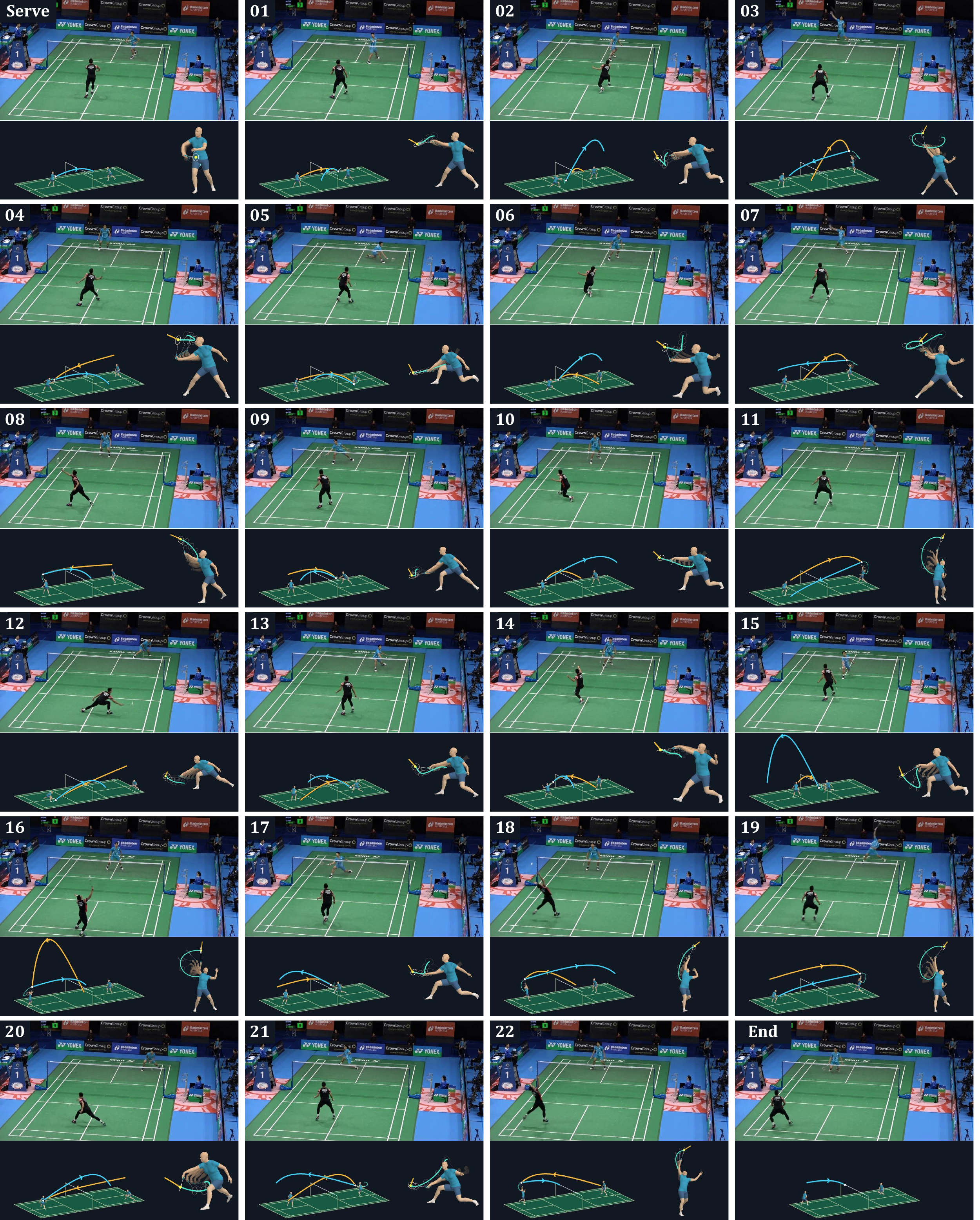}
\caption{One rally from serve to net. Each contact pairs the nearest broadcast frame with a fixed court view and a front view of the hitter. On court, gold shows the incoming flight and blue the outgoing flight. Arrows indicate flight direction. In the close-ups, faded poses trace the preceding 158\,ms and cyan follows the racket center.}
\Description{The serve and 22 returns in reading order. Each outgoing flight reappears as the incoming flight in the next panel. The final panel shows the last shot reaching the net.}
\label{appfig:play}
\end{figure*}

Of 1,197 returns, 1,179 use a local fit and 18 retain an earlier motion. Figure~\ref{appfig:play} shows a full rally.

Of 48 clears, one changes contact time and location and five change incoming velocity by less than 0.08\,m/s. For 41 of 42 unchanged shots, normalized distance after assembly is lower than for local \K{} (Table~\ref{tab:assembly}, mean reduction 0.050, 95\% interval $[0.038,0.062]$ across 22 resampled recordings).
\par\smallskip\noindent\begin{minipage}{\columnwidth}
\captionof{table}{Whole-arm DTW distance before and after assembly. The 42 clears retain the same shot conditions in both comparisons.}
\label{tab:assembly}
\centering
\begin{tabular}{@{}lrrr@{}}
\toprule
DTW $\downarrow$ & Local \K{} & Local \Dyn{} & Assembled\\
\midrule
Normalized (48) &0.428&0.376&0.375\\
Normalized (42) &0.423&0.374&0.373\\
Unscaled (48, rad/s) &16.66&15.66&15.61\\
\bottomrule
\end{tabular}
\end{minipage}\par\smallskip
Compared with local \K{}, 47 of 48 assembled swings have lower normalized distance and 39 have lower unscaled distance. The hand component increased slightly from 0.430 for local \Dyn{} to 0.433 after assembly. The aggregate score can mask visible joint artifacts (Fig.~\ref{fig:elbow}).

\par\smallskip\noindent\begin{minipage}{\columnwidth}
\centering
\includegraphics[width=.92\columnwidth]{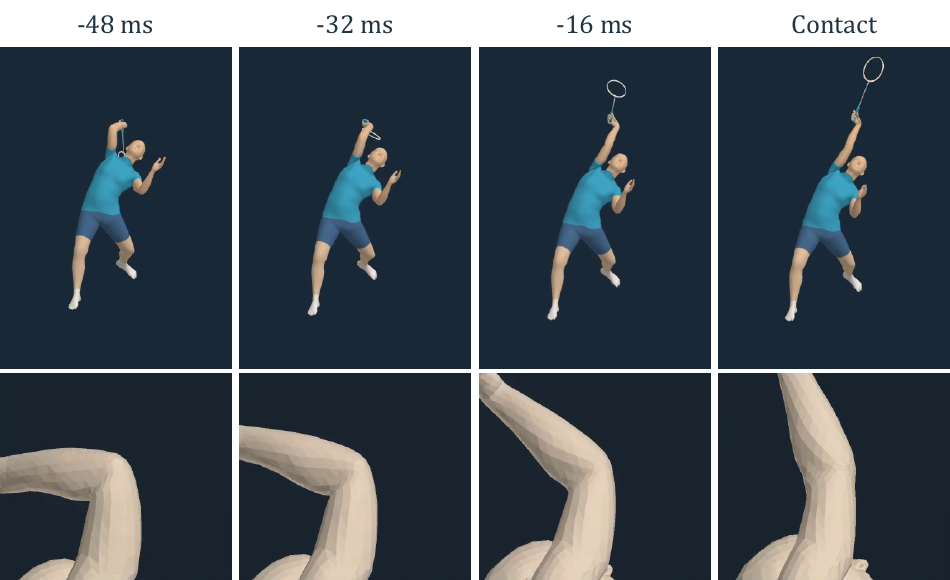}
\captionof{figure}{A limitation of the assembled motion. In this overhead return the racket reaches the cork, but a lateral bend is visible at the elbow 16\,ms before impact. The lower row magnifies the elbow from a second viewpoint.}
\Description{Four successive rendered poses and elbow close-ups show a sharp bend as the player extends the arm.}
\label{fig:elbow}
\end{minipage}\par

\paragraph{Geometry and playback.}
We average shoulder mesh intersection length over eight instants around impact. Of 1,179 local fits, 53 exceed 50\,mm initially and 11 after assembly. Five earlier motions also exceed this threshold. The 16 cases include one fast forehand and no clears. Armpit folds can cause small intersections.

At the 2,394 track boundaries, the 120 and 500\,Hz tracks differ in racket center velocity by 0.10\,m/s at the median and 0.35\,m/s at the 95th percentile over matched 2\,ms intervals.

\paragraph{Contact after sampling.}
Blending outside $\pm55$\,ms ($\pm3$\,ms for six transitions) preserves racket center position at impact to within 0.001\,mm. Stored velocities reproduce all target exit velocities within $10^{-5}$\,m/s. With centered differences at $\pm2$\,ms, the 95th percentile error is 0.41\,m/s overall and 0.87\,m/s on fast forehands.

\end{document}